%% file: acl_latex.tex
\documentclass[11pt]{article}

\usepackage[preprint]{acl}

\usepackage{times}
\usepackage{latexsym}

\usepackage[T1]{fontenc}

\usepackage[utf8]{inputenc}

\usepackage{microtype}

\usepackage{inconsolata}

\usepackage{graphicx}

\usepackage{booktabs}
\usepackage{array}
\usepackage{multirow}
\usepackage{enumitem}
\usepackage{amsmath}
\usepackage{amssymb}
\usepackage{xcolor}
\usepackage{colortbl}
\usepackage{tcolorbox}
\tcbuselibrary{skins}
\usetikzlibrary{shapes.misc, shapes.geometric, arrows.meta}
\definecolor{cFirst}{HTML}{D55E00}
\definecolor{cErr}{HTML}{CC79A7}
\definecolor{cOK}{HTML}{0072B2}
\definecolor{cPost}{HTML}{7F7F7F}
\definecolor{cEvid}{HTML}{009E73}
\colorlet{cErrD}{cErr!80!black}
\newcommand{\mkC}{\tikz[baseline=-0.75ex]\node[circle, fill=cOK, inner sep=1.7pt]{};}
\newcommand{\mkR}{\tikz[baseline=-0.75ex]\node[circle, fill=cErr, inner sep=1.7pt]{};}
\newcommand{\mkW}{\tikz[baseline=-0.75ex]\node[diamond, fill=cFirst, inner sep=1.6pt]{};}
\newcommand{\mkX}{\tikz[baseline=-0.75ex]\node[draw=cFirst, cross out, line width=1.1pt, inner sep=1.7pt]{};}
\newcommand{\mkP}{\tikz[baseline=-0.75ex]\node[circle, draw=cPost, fill=white, line width=0.8pt, inner sep=1.5pt]{};}
\newcommand{\ovstate}[2]{\textcolor{#1}{\textbf{#2}}}
\newcommand{\ovfirsterror}{\multicolumn{2}{@{}l@{}}{\tikz[baseline=-0.6ex]{\draw[cFirst, dash pattern=on 2.5pt off 1.5pt, line width=0.8pt] (0,0) -- ([xshift=-0.8pt]\textwidth,0); \node[fill=white, text=cFirst, font=\scriptsize\bfseries, anchor=west, inner sep=2pt] at (0.25,0) {first error: from here on, the entry is lost};}}\\[2pt]}
\newcommand{\ovlost}{\leavevmode\color{black!50}}
\newcommand{\ovhelped}[1]{\par\vspace{1.5pt}\colorbox{cEvid!14}{\parbox{\dimexpr\linewidth-2\fboxsep}{\textbf{Helped:} #1}}}
\newcommand{\ovturn}[1]{\multicolumn{2}{@{}l@{}}{\colorbox{black!6}{\parbox{\dimexpr\textwidth-2\fboxsep}{#1}}}\\[1pt]}
\usepackage{fontawesome5}
\definecolor{tkframe}{HTML}{0072B2}
\definecolor{tkfill}{HTML}{EDF4FA}
\newcounter{takeaway}
\newtcolorbox{takeawaybox}{enhanced, colback=tkfill, colframe=tkframe, boxrule=0.5pt, arc=2pt, left=4pt, right=4pt, top=2.5pt, bottom=2.5pt, boxsep=0pt, fontupper=\small, before skip=6pt, after skip=4pt}
\newcommand{\takeaway}[1]{\refstepcounter{takeaway}\begin{takeawaybox}{\color{tkframe}\faLightbulb[regular]\ \textbf{Takeaway \thetakeaway.}} #1\end{takeawaybox}}

\title{When a Second Look Helps Tool-Using Agents:\\ Timing and Information in Pre-Execution Checks}

\author{
  \textbf{Yiming Liu\textsuperscript{1}}\thanks{Correspondence: \href{mailto:ymliu@ou.edu}{\texttt{ymliu@ou.edu}}},
  \textbf{Ziyue Zhang\textsuperscript{1}},
  \textbf{Kepeng Zhou\textsuperscript{1}},
  \textbf{Xin Yu\textsuperscript{2}},
  \textbf{Chongle Pan\textsuperscript{1}},
  \textbf{Jie Cao\textsuperscript{1}}
\\
  \textsuperscript{1}University of Oklahoma \quad
  \textsuperscript{2}University of Utah
}

\begin{document}
\maketitle

\input{sections/00_abstract}
\input{sections/01_introduction}
\input{sections/02_related_work}
\input{sections/03_setup}
\input{sections/04_where}
\input{sections/05_what}
\input{sections/06_online}
\input{sections/07_discussion}
\input{sections/07_conclusion}
\input{sections/07_limitations}

\bibliography{custom}

\clearpage
\appendix
\input{sections/A_appendix}

\end{document}

%% file: sections/00_abstract.tex
\begin{abstract}
Tool-using agents often take a second look at a proposed action before it executes, but end-to-end evaluations do not show when this check helps or what it should show. We separate the two questions in controlled experiments with five open-weight models on the Berkeley Function Calling Leaderboard (BFCL) and $\tau$-bench, randomizing when a look happens and varying what it shows. A look helps before the first error and far less after it, but finding the wrong calls is not enough. On BFCL, a look that adds no information at exactly those calls raises task success by 3 points, whereas replacing them with correct ones raises it by 39. When the environment would reject a call, showing its error message in advance helps, but when a wrong call would run without error, none of the deployable cues we tested helps reliably across models. A check built from these findings raises Qwen3-8B's BFCL success from 18.1\% to 39.3\%. Without any modification, the same check also raises the official score on ToolSandbox and on two of the three $\tau^2$-bench domains, although the gain on retail is not reliable. This suggests that tools should explain their rejections and allow trial runs, and that checks should be judged by where they look and what they show.
\end{abstract}

%% file: sections/01_introduction.tex
\section{Introduction}
\label{sec:intro}

\begin{figure*}[t]
\centering
\scriptsize
\setlength{\tabcolsep}{0pt}
\renewcommand{\arraystretch}{1.05}
\begin{tabular}{@{}>{\raggedright\arraybackslash}p{9.55cm}@{\hspace{0.35cm}}>{\raggedright\arraybackslash}p{6.1cm}@{}}
{\footnotesize\textbf{(a) A failed run}}\enspace from BFCL & \textit{Label of the step $\cdot$ what helped there} \\[3pt]
\ovturn{\textbf{Turn 1.} User: ``\ldots\ I'm not sure how far it is from here in Crescent Hollow. \ldots''}
\mkR\ \texttt{estimate\_distance(cityA=\textquotesingle Crescent Hollow\textquotesingle, cityB=\textquotesingle your\_location\textquotesingle)}\newline
\hspace*{1em}$\rightarrow$ error: ``distance not found in database.'' & \ovstate{cErrD}{Rejected call}: it would return an error and change nothing. \\[1pt]
\mkC\ Reply: asks the user for a zip code. & \ovstate{cOK}{Correct}: asking is right, since the friend's city is still missing. \\[2pt]
\ovturn{\textbf{Turn 2.} User: ``My friend lives in Autumnville.''}
\mkR\ \texttt{estimate\_distance(cityA=\textquotesingle Crescent Hollow\textquotesingle, cityB=\textquotesingle Autumnville\textquotesingle)}\newline
\hspace*{1em}$\rightarrow$ error: ``distance not found in database.''\newline
\hspace*{1em}\textcolor{cEvid!70!black}{With our policy, the agent calls \texttt{get\_zipcode\_based\_on\_city} here and solves the entry in 6 of 6 runs.} &
\ovstate{cErrD}{Rejected call}.\ovhelped{the dry run's error and provenance, +8.1 points over a plain look.} \\[2pt]
\mkW\ Reply: ``\ldots\ Could you please provide the zip codes for Crescent Hollow and Autumnville?''\newline
\hspace*{1em}The agent could look them up with \texttt{get\_zipcode\_based\_on\_city}. &
\ovstate{cFirst}{Would-be first error}: a premature reply that ends the turn.\ovhelped{a plain look at the unsent reply, about +12 points for two models.} \\[2pt]
\ovfirsterror
\ovturn{\ovlost\textbf{Turn 3.} User: ``\ldots\ I want to calculate the logarithm of the distance you've just told me about \ldots''}
\ovlost\mkP\ \texttt{logarithm(value=0, base=10, precision=5)} $\rightarrow$ $-\infty$ &
\ovstate{black!60}{After the first error}\ovlost: a look changes the outcome far less. \\[5pt]
\multicolumn{2}{@{}l@{}}{\footnotesize\textbf{(b) A wrong call that runs without an error}\enspace\scriptsize from $\tau$-bench} \\[2pt]
\mkX\ User: ``\ldots\ I would like to cancel the bluetooth speaker from this order. Can you remove it?''\newline
\hspace*{1em}The agent proposes \texttt{cancel\_pending\_order}, which would cancel the whole order. &
\ovstate{cFirst}{Would-be first error}: the call would succeed, so a dry run shows no error. \\[3pt]
\multicolumn{2}{@{}l@{}}{\colorbox{cOK!10}{\parbox{\dimexpr\textwidth-2\fboxsep}{\centering\textbf{Only the conversation reveals the error.} The user asked to remove one item, not to cancel the whole order.}}} \\
\end{tabular}
\caption{A second look helps before the first error, but what it must show differs between rejected calls, premature replies and other would-be first errors. (a) A failed run of Qwen3-8B without second looks on a held-out BFCL entry, with the label of each step and what helped there. Gains are in points of task success. (b) A wrong call from $\tau$-bench that would run without an error.}
\label{fig:overview}
\end{figure*}

Language-model agents increasingly act for users through tools, creating files, placing trades, changing orders and sending messages. Because an executed call changes external state, a common safeguard is to check each proposed call before it runs. The agent may take a second look at the call, a critic or simulator may judge it, or a verified alternative may replace it \citep{ta2026reinforced,hamad2025toolcritic,zhang2026gecko,dai2026twincheck}. The reported gains of such checks are mixed. Predicting failures accurately does not mean that a check prevents them \citep{vasudev2026intervention}, and asking the agent again when it ends a turn can help one model family and hurt another \citep{zhao2026calibration}. It therefore remains unclear when a check can change the outcome of a task and what it must show the agent.

Existing checks are typically evaluated as a whole, with one end-to-end score for each check. However, each check combines its own choices of when to look, what to show and which model revises the action. For example, some checks look only when a probe or an uncertainty estimate predicts that a call is wrong \citep{yeats2026calls,healy2026internal,ye2026uqfc}. Agents also fail in different ways, from wrong calls that the environment would reject to replies that end the turn too early (Figure~\ref{fig:overview}). One score per check therefore leaves open which of these choices helps, and at which kind of failure.

To separate these choices, we study a simple check, which we call a \emph{second look}. Before a proposed tool call runs or a proposed reply ends the turn, the agent sees it once more and may keep it, change it or ask the user. We ask at which decisions a second look can change the outcome of the task and what it must show there. To answer the first question, we give plain second looks that add no information at random calls. We compare final task success with and without a look separately for correct calls, rejected calls, would-be first errors and calls after the first error, as labeled in Figure~\ref{fig:overview}a (\S\ref{sec:where}). To answer the second, we restart from the same saved state before a wrong call and vary only what the look shows, from oracle information derived from the gold actions to deployable information such as the error of a \emph{dry run}, which runs the call on a copy of the environment (\S\ref{sec:what}). Finally, we test whether complete policies built on these findings still help when they do not know which calls are wrong (\S\ref{sec:online}). We study five open-weight models on two benchmarks. BFCL's multi-turn tasks \citep{patil2025bfcl} cover simulated file systems, vehicles, trading, travel and messaging, and in $\tau$-bench's retail tasks \citep{yao2024taubench} an agent serves customers in an online store.

Our main findings are as follows.
\begin{itemize}[leftmargin=*,nosep]
\item \textbf{A second look helps before the first error, but finding the wrong calls is not enough.} On BFCL, a look at a would-be first error raised task success by 9.5 to 13.5 points for all five models, and a look after the first error changed it far less. Yet a plain look at exactly the wrong calls added 3.0 points, whereas replacing them with gold actions added 38.9 (\S\ref{sec:where}).
\item \textbf{What the look shows decides whether it helps.} At rejected calls, showing the dry run's error helped three models. At would-be first errors, no deployable cue we tested helped reliably across models, and the information that reveals the error is mostly in the conversation or known only to the user (\S\ref{sec:what} and \S\ref{sec:discussion}).
\item \textbf{Most online gain comes from checking replies that would end the turn.} A policy built from these findings raised Qwen3-8B's BFCL success from 18.1\% to 39.3\%, and two thirds of the gain came from checking such replies. The gain held in a planned replication on entries the policy had never been run on, although a thinking agent with the same check scored higher. When we ran the same policy without modification on ToolSandbox and $\tau^2$-bench, it also raised the official score on ToolSandbox and on the telecom and airline domains, although not reliably on retail (\S\ref{sec:online}).
\end{itemize}
These findings suggest that tools should state which argument or prerequisite makes them reject a call, for instance through a dry run. They also suggest that a check should be judged by where it looks, what it shows and whether the task succeeds (\S\ref{sec:discussion}).

%% file: sections/02_related_work.tex
\section{Related Work}
\label{sec:related}

\paragraph{Which part of a check matters?}
Pre-execution checks of tool use include sparse neuron readouts~\citep{ke2026prisms}, deterministic validators~\citep{garimella2026saag,althoubi2026look,reddy2026reason}, contracts that gate a call on verified pre- and postconditions~\citep{liu2026toolgate} and reconsideration before writes~\citep{chen2026service}. These studies differ in what they inspect, how they intervene and what they measure. Their reported gains therefore do not show which design choice improves task success. We instead score each part of a check separately by final task success: when a second look happens, what it shows and which model reconsiders.

\paragraph{Is detection the bottleneck?}
Language models rarely fix their own mistakes without external feedback~\citep{huang2024cannot,kamoi2024when,stechly2024self,gou2024critic}, but they fix many once told where a mistake is~
\citep{tyen2024cannot}, which suggests that the hard part is finding the error. Work on checks has focused on detection, but accurate failure prediction does not make an intervention effective~\citep{vasudev2026intervention,zhang2026calibrationcontrol,min2025selfregulation,yuan2026hidden}. In a text game, an agent repaired its errors mainly when shown the valid actions, and hardly when shown only where it failed \citep{ray2026structured}. Benchmarks such as CRITICTOOL and ReflecTool-Bench test whether a model recognizes and corrects tool-call errors that were curated or injected \citep{huang2025critictool,liu2026reflectool}. But they do not show which information helps an agent finish a task after its own errors. We therefore vary what a check shows at an agent's own errors and measure the final task success. Each of these effects has therefore been observed before \citep{tyen2024cannot,vasudev2026intervention,ray2026structured}. Our contribution is to study timing and information together, and we find that the information a look needs differs between rejected calls, wrong calls that run without an error, and premature replies.

\paragraph{Where should a check act?}
A common failure is that an agent ends its turn by claiming that a task is done when it is not \citep{advani2026confident}. Some checks act at the end of a turn rather than at a call. They ask the agent again whether it has finished, or check whether the task is actually complete \citep{zhao2026calibration,zhang2026gecko,zhang2026veriharness,liu2026ect}. Analyses of agent failures locate the decisive step of failed runs in hindsight \citep{he2026pivotopd,zhu2026aed,qi2026trajdebug} and report that agents often fail to recover from a first mistake \citep{rahman2026locating}. Since they examine only failed runs, they show where failures begin, not whether a check there would help. We instead label every proposed action before it executes and randomize a second look at each proposed call, so its effect can be compared before and after the first error.

%% file: sections/03_setup.tex
\section{Study Design}
\label{sec:setup}

A \emph{second look} asks the agent to reconsider a proposed action before it is executed, a step that SABER calls targeted reflection \citep{cuadron2025saber} and ToolCritic calls correction from critic feedback \citep{hamad2025toolcritic}. We use a separate term because a look may add outside information and may be taken by another model. The proposed action is quoted back to the agent in a new user message, followed by a fixed instruction. The instruction says that the action has not been executed and the agent may keep it, replace it or ask the user. Here, a second look can be taken at a \emph{proposed call} or a text reply that would end the agent's turn, which we define as the \emph{decision to stop}. Second looks differ only in the information placed between the proposed action and this instruction, and a \emph{plain} second look adds none (Appendix~\ref{app:setup}).

\input{tables/tab_labels}

\subsection{Benchmarks and Models}
\label{sec:setup-env}
To compare second looks fairly, we save the conversation and the environment just before a proposed call, start second looks from there, and compare each proposed call with the gold action at that step. This needs a benchmark whose state persists across steps and can be saved and restored at any step, with a gold action for every step and an official evaluation without a judge model.

 We therefore use the multi-turn categories of BFCL V4~\citep{patil2025bfcl}, the only surveyed benchmark that meets all four requirements (Table~\ref{tab:benchmarks}, Appendix~\ref{app:benchmarks}). We split their 800 entries by scenario into 480 development and 320 held-out entries and score them with BFCL's official evaluation, with its earlier V3 rule in Appendix~\ref{app:checkers}.

To test whether the findings carry over to a different setting, we repeat the main analyses on $\tau$-bench's retail domain~\citep{yao2024taubench}, whose simulated user answers every reply of the agent. Its gold actions are complete only for writes, the calls that change the database, so we label only writes. We run its 115 retail test tasks with the official reward and a Qwen3-14B user simulator at temperature 0 (Appendix~\ref{app:setup-env}), use its 500 synthetic training tasks for one timing comparison (\S\ref{sec:where-timing}), and report its 50 airline tasks only descriptively.

\label{sec:setup-agents}
 The main model we use is Qwen3-8B~\citep{yang2025qwen3}; Qwen3-4B, 14B and 32B test scale, and Gemma-4-12B-it~\citep{gemmateam2026gemma4} tests a second family. Each model runs as the agent in the same tool-calling loop (Appendix~\ref{app:setup-agent}).
 The agent proposes actions without thinking and takes the second look in thinking mode, a choice we fixed on the BFCL development entries. As a reference, the \emph{thinking agent} runs Qwen3-8B with thinking before every action (\S\ref{sec:online}).

\subsection{Labels and Information}
\label{sec:setup-states}
The results use two sets of terms, a label for each proposed action and the information a second look can add.

We label every proposed action before it is executed; only the analysis and the oracle references use the labels. We replay the gold actions alongside each episode, and the history stays \emph{gold-consistent}, on the gold path, until an executed call departs from them. Table~\ref{tab:labels} defines the four labels and shows each on the run of Figure~\ref{fig:overview}a. Executing a would-be first error would make it the first error of the run. Rejected calls and would-be first errors at calls are the \emph{wrong calls}. A rejected call keeps the history gold-consistent because it changes nothing. As in the official evaluation and the $\tau$-bench reward, it counts as a no-op rather than an error, although our analysis plans had counted it as one (Appendix~\ref{app:labels}).

\label{sec:setup-cues}
To learn what the agent needs to see at a second look (\S\ref{sec:what}), we add different types of information to the plain second look. Table~\ref{tab:infoexample} shows each for the first call in Figure~\ref{fig:overview}a. \emph{Oracle} types come from the gold actions, which no deployed check has. They add in turn that the call is wrong, the error type and where it is wrong, without giving the correct value. \emph{Deployable} types need no gold actions. The stop check is one of them, used at the decision to stop rather than at a call, on BFCL at the first reply of each turn and on $\tau$-bench at every reply.

\subsection{Designs and Statistics}
\label{sec:setup-designs}
Comparing whole checks cannot separate their choices, because a check that changes one action also changes everything the agent sees afterwards. We therefore use three designs for the questions of \S\ref{sec:where}, \S\ref{sec:what} and \S\ref{sec:online}, respectively.

\paragraph{Randomized second looks (\S\ref{sec:where}).}
To measure where a second look pays off (\S\ref{sec:where}), a coin decides at every proposed call whether the agent gets one plain second look. The coin gives a look with probability 0.5 in most runs and between 0.1 and 0.9 in further Qwen3-8B runs on BFCL. These runs cover all 800 BFCL entries and the 115 $\tau$ retail test tasks. Each call is labeled before the coin is drawn, so calls of the same label with and without a look differ only by chance, and the difference in their final task success estimates the effect of one look at such a call. Earlier calls in the same episode also got random looks, so this estimate averages over episodes with and without such earlier looks. We estimate the effect within each run, giving more weight to more precise estimates (Appendix~\ref{app:collection}).

\input{tables/tab_infoexample}

\paragraph{Matched states (\S\ref{sec:what}).}
To compare these types of information (\S\ref{sec:what}), we hold the decision fixed. We save the state just before each wrong proposed call in the held-out BFCL runs and give the agent one second look with each type of information from that same state. The resulting action is executed, the agent continues to the end of the entry without further second looks, and we score task success. Since every type starts from the same state, differences in success come only from what the look showed. In the same way, Qwen3-32B takes the second look while Qwen3-8B continues, to test whether a larger reviser can replace the information.

\paragraph{Online policies (\S\ref{sec:online}).}
Finally, to test whether the findings hold without labels, we run complete policies end to end on the held-out BFCL entries and the $\tau$ retail test tasks, including a policy built from \S\ref{sec:where} and \S\ref{sec:what} (\S\ref{sec:online}). Qwen3-8B has six runs per policy and two without any second look, and other models, the thinking agent and reruns have three. Because our analyses shaped the online policies, we rerun the main policy comparison on the development entries, on which the policy had never run.

\label{sec:setup-outcomes}
We report task success under each benchmark's official evaluation. Differences are paired, in percentage points, with 95\% bootstrap confidence intervals clustered by BFCL scenario or $\tau$-bench user, written as +12.3 [6.9, 18.2]. A difference is \emph{detected} when its interval excludes zero. Tests marked \emph{planned} were specified, with their analysis, before their runs, and use 97.5\% intervals when they test several hypotheses (Appendix~\ref{app:outcomes}; Table~\ref{tab:overnight}); all other analyses are post hoc. We repeat the analyses under BFCL's earlier V3 rule and without the 14 scenarios that use TwitterAPI, and the text notes where a conclusion changes (Appendices~\ref{app:checkers} and~\ref{app:leak}).

%% file: tables/tab_labels.tex
\begin{table}[t]
\centering
\footnotesize
\setlength{\tabcolsep}{3pt}
\renewcommand{\arraystretch}{1.08}
\newcommand{\grp}[2]{\rowcolor{black!9}\multicolumn{3}{@{}l}{\hspace{3pt}\textbf{#1}\enspace{\color{black!60}#2}}\\}
\newcommand{\sep}{\arrayrulecolor{black!18}\specialrule{0.3pt}{0pt}{0pt}\arrayrulecolor{black}}
\begin{tabular}{@{}>{\raggedright\arraybackslash}p{1.7cm}>{\raggedright\arraybackslash}p{2.85cm}>{\raggedright\arraybackslash}p{2.7cm}@{}}
\toprule
\textbf{Label} & \textbf{The proposed action} & \textbf{In Figure~\ref{fig:overview}a} \\
\midrule
\grp{On the gold path}{no error executed yet}
Correct & matches a gold action still to be done & turn 1, the reply asking for a zip code \\ \sep
Rejected call & would return an error and change nothing & turn 1, \texttt{estimate\_distance} with \texttt{cityB=\allowbreak\textquotesingle your\_location\textquotesingle} \\ \sep
Would-be first error & any other action, including a premature reply, one that ends the turn too early & turn 2, the reply asking for both zip codes \\
\grp{Off the gold path}{an error was executed}
After the first error & any later action & turn 3, \texttt{logarithm} with \texttt{value=0} \\
\bottomrule
\end{tabular}
\caption{The four labels of a proposed action, assigned before it is executed. The band says whether an error has already been executed; the last column gives the step of Figure~\ref{fig:overview}a with that label.}
\label{tab:labels}
\end{table}

%% file: tables/tab_infoexample.tex
\begin{table}[t]
\centering
\footnotesize
\setlength{\tabcolsep}{4pt}
\renewcommand{\arraystretch}{1.08}
\newcommand{\grp}[2]{\rowcolor{black!9}\multicolumn{2}{@{}l}{\hspace{3pt}\textbf{#1}\enspace{\color{black!60}#2}}\\}
\newcommand{\sep}{\arrayrulecolor{black!18}\specialrule{0.3pt}{0pt}{0pt}\arrayrulecolor{black}}
\newcommand{\desc}[1]{\leavevmode{\color{black!60}#1}}
\begin{tabular}{@{}>{\raggedright\arraybackslash}p{2.35cm}>{\raggedright\arraybackslash}p{5.05cm}@{}}
\toprule
\textbf{Information} & \textbf{What the second look adds} \\
\midrule
\grp{Oracle}{derived from the gold actions}
Correctness feedback & ``This call is incorrect.'' \\ \sep
\quad + error type & ``\ldots\ required information may be missing from the request \ldots'' \desc{(a placebo names a wrong type)} \\ \sep
\quad + gold hint & ``\ldots\ the user has not given a value that this request needs \ldots'' \\
\grp{Deployable}{no gold actions}
Dry run & \desc{the error of running the call on a copy:} \texttt{\{"error": "distance not found in database."\}} \\ \sep
Provenance & \desc{values found in no message or tool output:} \texttt{estimate\_distance.cityB = "your\_location"} \\ \sep
Stop check & \desc{the turn's request and the calls so far, then:} ``Check whether every operation the user asked for in this turn has been carried out \ldots'' \\
\bottomrule
\end{tabular}
\caption{Examples of the information a second look can add, for the first call in Figure~\ref{fig:overview}a, which asks for the distance to \texttt{"your\_location"}. Text in quotes or in code font is what the agent received; gray text is our description. The stop check acts at the decision to stop, the others at proposed calls. Oracle information is cumulative, and the evidence cue combines the dry run and provenance.}
\label{tab:infoexample}
\vspace{-10pt}
\end{table}

%% file: sections/04_where.tex
\section{At Which Decisions Does a Second Look Help?}
\label{sec:where}
\input{tables/main_value}
We answer this question in two steps. We first give plain second looks at random and measure, for each label of the proposed call, how one look changes final task success, and describe where would-be first errors occur (\S\ref{sec:where-helps}). We then test whether looking only at the wrong calls, which we call \emph{perfect timing}, beats looking at every call, and compare perfect timing with replacing the wrong calls by gold actions, to see how much timing alone can gain (\S\ref{sec:where-timing}).

\subsection{Where a Look Helps}
\label{sec:where-helps}

\paragraph{A second look helps before the first error and far less after it.}
On BFCL, a look at a would-be first error raised success by 9.5 to 13.5 points for all five models (Table~\ref{tab:valuemap}). A look at a rejected call helped less, by 2.7 to 6.7 points, and was detected for three models. After the first error had been executed, a look changed success by at most 1.3 points, and at correct calls it did no detected harm under the official evaluation (Appendix~\ref{app:where}). On $\tau$-bench the pattern was weaker: the effect at would-be first errors was detected only for Qwen3-8B and Qwen3-14B.

Part of the small effect after the first error is built into BFCL's score, because an entry fails as soon as any of its turns has failed. We therefore re-scored the same randomized runs by current-turn success (Table~\ref{tab:curturn}). With this outcome, a look at a would-be first error raised success by 11.9 to 22.3 points, whereas a look after the first error raised it by only 0.3 to 3.0 points, an effect that was detected for three of the five models. This smaller gain arose in later turns rather than in the turn in which the error occurred.

\begin{figure}[t]
\centering
\includegraphics[width=\columnwidth]{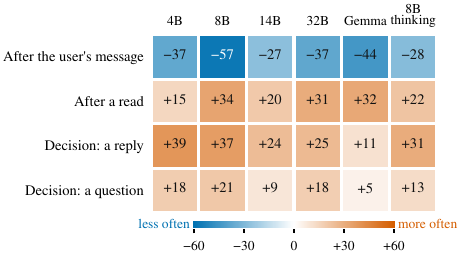}
\caption{On BFCL, would-be first errors come mid-turn and are mostly replies or questions. How much more often (orange) or less often (blue) each feature occurs at would-be first errors than at correct actions in the same turn, in points, for five models and the thinking agent; a read is a call that only queries the environment. Every 95\% interval excludes zero.}
\label{fig:behaviormain}
\end{figure}

\paragraph{Would-be first errors are mostly premature replies or questions.}
Compared with correct actions in the same turn, would-be first errors rarely came right after the user's message and more often after a read, that is, mid-turn, and they were more often a text reply or a question to the user than a call (Figure~\ref{fig:behaviormain}). This held for all six BFCL agents on held-out entries, whereas on $\tau$-bench Qwen3-8B's would-be first errors came right after the user's message more often. Many of these are premature replies at the decision to stop, where the stop check acts (\S\ref{sec:what-stop}). Before wrong writes, the thinking agent's reasoning less often included planning and reflection (Table~\ref{tab:thoughts} in Appendix~\ref{app:behavior}). These analyses are exploratory, and planned triggers built on such patterns found no gain (Appendix~\ref{app:behavior}).

\input{tables/main_timing}

\begin{table}[t]
\centering
\footnotesize
\setlength{\tabcolsep}{2pt}
\begin{tabular}{@{}lrrrrr@{}}
\toprule
 & \multicolumn{4}{c}{Qwen3} & \\
\cmidrule(lr){2-5}
Look at & 4B & 8B & 14B & 32B & Gem. \\
\midrule
Would-be first error & \textbf{+15.7} & \textbf{+22.3} & \textbf{+18.7} & \textbf{+17.6} & \textbf{+11.9} \\
After the first error & \textbf{+2.5} & \textbf{+2.4} & \textbf{+3.0} & +0.8 & +0.3 \\
\quad same turn as the error & +1.1 & +0.7 & $-$0.1 & 0.0 & \textbf{$-$4.7} \\
\quad later turns & \textbf{+2.7} & \textbf{+2.6} & \textbf{+3.7} & +0.9 & +1.8 \\
\bottomrule
\end{tabular}
\caption{With current-turn success as the outcome, a look still helps several times more before the first error than after it. We re-score the randomized BFCL runs of Table~\ref{tab:valuemap} by whether the turn in which the look happens passes BFCL's state and response checks, and report the change in points from one plain look. Bold marks effects whose 95\% CI excludes zero.}
\label{tab:curturn}
\end{table}

\input{tables/main_rq2}

\subsection{Whether Timing Pays Off}
\label{sec:where-timing}

\paragraph{Looking only at the wrong calls pays off for some agents.}
If a look helps mainly at would-be first errors, a trigger that finds them should beat a look at every call. Planned tests compared the two (Table~\ref{tab:timing}). For models without thinking on BFCL, this was not the case. A look at every call succeeded at least as often as perfect timing, though not robustly for Qwen3-8B (Appendix~\ref{app:overnight}; Table~\ref{tab:leak}), and looks chosen by a hidden-state probe, which detects wrong calls well (AUROC 0.884; Appendix~\ref{app:policies}), did no better than random looks at the same rate (Appendix~\ref{app:intervals}). Timing mattered only for the thinking agent and on $\tau$-bench's synthetic tasks, where a look at every call did not raise success but perfect timing raised it by about 3 points.

\paragraph{Even perfect timing gains far less than the right action.}
For Qwen3-8B on the held-out BFCL entries, where it succeeds on 18.1\%, a plain look at exactly the wrong calls added 3.0 points [0.7, 5.6] in the original runs, whereas replacing them with gold actions added 38.9 [31.0, 47.0]. Both act at the same decisions, so the gap is a matter of information, which \S\ref{sec:what} examines. Replacing every wrong action while the run still follows the gold path adds 77.4 points, and about a third of this gain lies at premature replies, which end the turn too early (post hoc; Appendix~\ref{app:intervals}). Most existing checks act only at proposed calls and never see such replies.

\takeaway{A second look helps mainly before the first error, but finding those calls is not enough. Even a look at exactly the wrong calls gains far less than the right action there, so what the look shows matters more than its timing.}

%% file: tables/main_value.tex
\begin{table}[t]
\centering
\small
\setlength{\tabcolsep}{3pt}
\begin{tabular}{@{}lrrrr@{}}
\toprule
 & Would-be & Rejected & After the & Correct \\
Model & first error & call & first error & call \\
\midrule
\multicolumn{5}{@{}l}{\textit{BFCL, 800 entries}} \\
\quad Qwen3-4B & \textbf{+9.5} & \textbf{+6.2} & +0.3 & $-$1.5 \\
\quad Qwen3-8B & \textbf{+10.4} & \textbf{+6.7} & \textbf{+0.4} & $-$0.9 \\
\quad Qwen3-14B & \textbf{+13.5} & \textbf{+6.4} & +0.4 & $-$1.9 \\
\quad Qwen3-32B & \textbf{+12.4} & +4.7 & $-$0.5 & +0.8 \\
\quad Gemma-4-12B & \textbf{+10.9} & +2.7 & $-$1.3 & $-$0.4 \\
\multicolumn{5}{@{}l}{\textit{$\tau$ retail, 115 test tasks}} \\
\quad Qwen3-4B & +2.9 & +3.4 & 0.0 & $-$0.5 \\
\quad Qwen3-8B & \textbf{+5.2} & $-$0.1 & $-$0.2 & +0.6 \\
\quad Qwen3-14B & \textbf{+6.1} & +4.0 & +1.0 & $-$1.2 \\
\quad Gemma-4-12B & +1.9 & +3.0 & 0.0 & +1.4 \\
\bottomrule
\end{tabular}
\caption{A second look helps most at would-be first errors and far less after the first error. Each cell is the change in task success, in points, from one randomly assigned plain look at a call with that label. Bold: the 95\% CI excludes zero; Table~\ref{tab:value} gives the intervals.}
\label{tab:valuemap}
\end{table}

%% file: tables/main_timing.tex
\begin{table}[t]
\centering
\footnotesize
\setlength{\tabcolsep}{2pt}
\begin{tabular}{@{}lrrrl@{}}
\toprule
 & No & Every & Only wrong & Every call vs. \\
Model & look & call & calls & only wrong \\
\midrule
\multicolumn{5}{@{}l}{\textit{BFCL, 320 held-out entries}} \\
\quad Qwen3-8B & 18.1 & 22.5 & 22.1 & not worse \\
\quad Gemma-4-12B & 41.6 & 50.3 & 45.4 & better \\
\quad Thinking agent & 39.1 & 37.2 & 42.1 & worse \\
\multicolumn{5}{@{}l}{\textit{$\tau$ retail, 500 synthetic tasks}} \\
\quad Qwen3-8B & 64.1 & 62.3 & 67.5 & worse \\
\bottomrule
\end{tabular}
\caption{Looking only at the wrong calls paid off for the thinking agent and on $\tau$-bench, not for models without thinking on BFCL. Task success (\%) with no look, from the original runs, and with a look at every call or only at the wrong calls, from new planned runs. \emph{Not worse} rules out a loss of 3 points or more; \emph{better} and \emph{worse} are detected differences. Table~\ref{tab:overnight} gives the intervals.}
\label{tab:timing}
\end{table}

%% file: tables/main_rq2.tex
\begin{table*}[t]
\centering
\small
\setlength{\tabcolsep}{4pt}
\begin{tabular}{@{}llrrrr@{}}
\toprule
 & & \multicolumn{2}{c}{157 rejected calls} & \multicolumn{2}{c}{154 would-be first errors} \\
\cmidrule(lr){3-4}\cmidrule(l){5-6}
 & What the second look shows & Success & vs.\ plain & Success & vs.\ plain \\
\midrule
\multirow{2}{*}{None} & No second look & 2.5 & \textbf{$-$8.3} & 0.0 & \textbf{$-$16.0} \\
 & Plain second look & 10.8 & -- & 16.0 & -- \\
\midrule
\multirow{3}{*}{Deployable} & Evidence cue: dry run's error and provenance$^{a}$ & 19.1 & \textbf{+8.1} & 18.0 & +1.1 \\
 & Conversation checker, Qwen3-8B & 10.0 & $-$0.8 & 26.8 & +10.8 \\
 & Conversation checker, Qwen3-32B & 12.5 & +1.7 & 29.2 & +13.2 \\
\midrule
\multirow{4}{*}{Oracle} & Correctness feedback & 15.9 & \textbf{+5.1} & 26.6 & \textbf{+10.6} \\
 & \quad + a wrong error type (placebo) & 15.1 & \textbf{+4.2} & 20.6 & +4.5 \\
 & \quad + the true error type & 17.6 & \textbf{+6.8} & 23.4 & \textbf{+7.4} \\
 & \qquad + where the call is wrong (gold hint) & 20.8 & \textbf{+10.0} & 36.1 & \textbf{+20.1} \\
\midrule
\multirow{2}{*}{\shortstack[l]{Qwen3-32B\\reconsiders}} & Plain second look & 15.9 & \textbf{+5.1} & 19.5 & +3.5 \\
 & Gold hint & 22.9 & \textbf{+12.1} & 40.9 & \textbf{+24.9} \\
\bottomrule
\end{tabular}
\caption{At rejected calls, the dry run's error helped about as much as the gold hint; at would-be first errors, no deployable cue helped reliably. Task success (\%) when runs restart just before Qwen3-8B's wrong calls, and its change in points from a plain look. Each indented row adds to the row it is indented under; bold: the 95\% CI excludes zero. $^{a}$Against a plain look in the evidence cue's own prompt format, so not exactly the column difference.}
\label{tab:rq2}
\end{table*}

%% file: sections/05_what.tex
\section{What Must a Second Look Show?}
\label{sec:what}
\S\ref{sec:where} found that a look helps before the first error but that timing alone gains little. We now ask what the look must show, first at wrong calls (\S\ref{sec:what-calls}) and then at the decision to stop (\S\ref{sec:what-stop}).

\subsection{At Wrong Calls}
\label{sec:what-calls}
We vary what the look shows at the matched states of \S\ref{sec:setup-designs}, which are 311 wrong proposed calls in Qwen3-8B's held-out BFCL runs, each with a wrong argument value or in the wrong order. Of these, 157 are rejected calls and 154 would-be first errors (Table~\ref{tab:rq2}), and Appendix~\ref{app:what} repeats the analysis for Qwen3-14B and Gemma. Over all 311 states, a plain look raised success from 1.3\% to 13.4\%, and the gold hint added a further 15.0 points (97.5\% interval [5.7, 26.8]).

\paragraph{At rejected calls, the dry run's error helps.}
At calls the environment would reject, the evidence cue raised success by 8.1 points over a plain look (97.5\% interval [2.0, 18.1]), close to the gold hint's 10.0, and it also helped Qwen3-14B and Gemma (Appendix~\ref{app:what}). A planned test traced the gain to the dry run's error, not the provenance list, and replacing the error with the bare notice ``The call failed.'' lowered Qwen3-14B's success, though not robustly (Appendix~\ref{app:overnight}).

\paragraph{At would-be first errors, no deployable cue helped reliably across models.}
At calls that would run without an error, the gold hint added 20.1 points over a plain look and correctness feedback 10.6. Over all 311 states, naming the true error type rather than a wrong one added nothing detected. No deployable cue we tested helped reliably across models. The evidence cue added 1.1 points, since a tool call that executes returns no error to show. A \emph{conversation checker}, a second model that reports each argument contradicting the user or appearing nowhere in the conversation, added 10.8 points as Qwen3-8B and 13.2 as Qwen3-32B, but neither gain was detected, so these tests cannot tell us whether such a checker helps. Other deployable cues helped at most one model (Appendices~\ref{app:what}, \ref{app:overnight} and~\ref{app:intervals}).

\paragraph{A larger reviser does not replace the information.}
In a planned test, Qwen3-32B reconsidered the same 311 calls and Qwen3-8B continued each run. Without added information, the larger model added 4.3 points [0.6, 9.2] over Qwen3-8B, whereas Qwen3-8B with the gold hint outperformed it by 10.7 (97.5\% interval [2.5, 21.8]). The gold hint also helped Qwen3-32B (Appendix~\ref{app:overnight}).

\subsection{At the Decision to Stop}
\label{sec:what-stop}

At the decision to stop, the look matters more than what it shows. Premature replies are a large share of would-be first errors, and most hand the turn back, for instance by asking the user to confirm a requested operation (post hoc; Appendix~\ref{app:protocol}). In online runs on the held-out entries, a plain second look at the first reply of each turn raised Qwen3-8B's success from 18.1\% to 30.5\% (+12.3 [6.9, 18.2]), and a planned test on new runs replicated this gain for Qwen3-14B (Table~\ref{tab:overnight}, D). For Qwen3-8B, adding the turn's request and the executed calls, as the stop check does, added no detected gain (+0.5 [$-$1.6, 2.8]), whereas showing the request and gold calls of another scenario removed the gain (Table~\ref{tab:stop} in Appendix~\ref{app:what}).

\takeaway{At rejected calls, the dry run's error helped, whereas at would-be first errors no deployable cue helped reliably across models. At the decision to stop, the look itself helped, and for Qwen3-8B added content showed no detected gain.}

%% file: sections/06_online.tex
\section{Do the Findings Hold Online?}
\label{sec:online}

\input{tables/main_online}

\begin{table}[t]
\centering
\footnotesize
\setlength{\tabcolsep}{1.5pt}
\begin{tabular}{@{}lrrrrr@{}}
\toprule
 & No & Our & & Stop & Calls \\
Benchmark & look & policy & Gain [95\% CI] & check & + cue \\
\midrule
ToolSandbox & 0.501 & 0.672 & \textbf{+17.0} [12.5, 21.8] & \textbf{+5.3} & \textbf{+15.4} \\
$\tau^2$ telecom & 7.7 & 17.5 & \textbf{+9.9} [3.9, 16.0] & +2.2 & \textbf{+7.5} \\
$\tau^2$ airline & 17.5 & 27.5 & \textbf{+10.0} [2.0, 18.0] & +0.5 & \textbf{+10.0} \\
$\tau^2$ retail & 26.8 & 31.4 & +4.6 [$-$0.2, 9.6] & +2.6 & +1.4 \\
\bottomrule
\end{tabular}
\caption{Our policy, run without modification on four further benchmarks, with Qwen3-8B as the agent and Qwen3-14B as the simulated user. For ToolSandbox we report the official similarity score on the 728 scenarios that do not need a RapidAPI key, with two runs per scenario and intervals computed over 91 task families. For $\tau^2$-bench we report task success (\%) on 114, 50 and 114 tasks, with four trials per task and intervals computed over tasks. Gains are in points, and the last two columns show the gain from the stop check alone and from the look at every call with the evidence cue alone. Bold marks gains whose 95\% CI excludes zero.}
\label{tab:beyond}
\end{table}

\begin{table}[t]
\centering
\footnotesize
\setlength{\tabcolsep}{2pt}
\begin{tabular}{@{}lcccc@{}}
\toprule
 & Official & V3 & No Twit- & Isolated \\
Finding on BFCL & rule & rule & terAPI & rerun \\
\midrule
Our policy's gain & \checkmark & \checkmark & \checkmark & \checkmark \\
Stop check's gain & \checkmark & \checkmark & \checkmark & \checkmark \\
Evidence cue's gain & \checkmark & \checkmark & \checkmark & $\circ$ \\
\midrule
\multicolumn{5}{@{}l}{\textit{Thinking agent}} \\
Stop check's gain & \checkmark & $\circ$ & -- & -- \\
Advantage over our policy & \checkmark & $\circ$ & -- & -- \\
\bottomrule
\end{tabular}
\caption{Robustness of the online findings for Qwen3-8B on BFCL. A check mark means that the effect was detected, a circle that it was not detected, and a dash that the comparison was not run. The isolated rerun uses the official rule. The underlying numbers are reported in Tables~\ref{tab:online} and~\ref{tab:leak} and in Appendices~\ref{app:checkers} and~\ref{app:iso}.}
\label{tab:robust}
\end{table}

We now run complete policies end to end on BFCL, with and without thinking, and on $\tau$-bench. Our policy follows from \S\ref{sec:where} and \S\ref{sec:what}. It looks at every proposed call, since perfect timing added little for models without thinking on BFCL, and shows the evidence cue, whose dry-run error helped at rejected calls. Finally, it adds a stop check at the first reply of each turn, since many would-be first errors are premature replies (\S\ref{sec:where-helps}).

\paragraph{Our policy raised Qwen3-8B's task success on BFCL.}
As Table~\ref{tab:policy} shows, it raised success on the held-out entries from 18.1\% to 39.3\% (+21.2 [15.4, 27.1]). The gain held in two reruns. In a planned test on the 480 development entries, on which the policy had never run, it raised success from 14.7\% to 39.7\% (+24.9 [19.8, 30.3]; Appendix~\ref{app:dr}), and with new seeds in an isolated environment, from 18.5\% to 38.3\% (Appendix~\ref{app:iso}). Table~\ref{tab:robust} summarizes which of these online findings are robust.

\paragraph{Most of the gain came from checking replies rather than calls.}
Table~\ref{tab:policy} adds the components one at a time. Looks at every call alone reached 21.4\%, the stop check at replies added 14.0 points [9.6, 18.7], and the evidence cue at calls a further 4.0. The stop check's gain held for Qwen3-14B and Gemma, and the evidence cue's for Qwen3-4B, 14B and 32B, though not for Gemma or in the isolated rerun (Appendices~\ref{app:intervals} and~\ref{app:iso}; Table~\ref{tab:online}). Existing checks show the same pattern. Seven checks from five existing methods, adapted to act at proposed calls in our harness, reached at most 20.3\% (GATS \citep{zhang2026gecko}), and none raised success detectably, except two variants of GATS under the V3 rule (supplementary material). SRI \citep{zhao2026calibration}, which re-queries the agent when it ends a turn without a tool call, raised success by 5.8 points [2.0, 10.1], also for Gemma and Qwen3-14B. These numbers evaluate our adaptations, not the original methods (Appendix~\ref{app:policies}).

\paragraph{With thinking, only the stop check helped.}
For the thinking agent, second looks at every proposed call added no detected gain, whereas the stop check added 6.4 points [2.6, 10.3]. Our policy, which proposes without thinking, reached 39.3\%, against 39.1\% for the thinking agent, with 9\% fewer tokens. The thinking agent with the stop check scored 6.1 points higher than our policy. Under the V3 rule, neither this gap nor the stop check's gain was detected (Appendix~\ref{app:online}).

\paragraph{Beyond BFCL, the unchanged policy helped on three of four further benchmarks.}
We ran the policy with no change on ToolSandbox \citep{lu2025toolsandbox} and on the telecom, airline and retail domains of $\tau^2$-bench \citep{barres2025tau2} (Table~\ref{tab:beyond}). ToolSandbox and $\tau^2$ telecom played no part in designing the policy. The official score rose on ToolSandbox (+17.0 points [12.5, 21.8]), on $\tau^2$ telecom (+9.9 [3.9, 16.0]) and on $\tau^2$ airline (+10.0 [2.0, 18.0]), whereas the gain on $\tau^2$ retail was not reliable (+4.6 [$-$0.2, 9.6]). On its own, the stop check added between 0.5 and 5.3 points, and this gain was detected only on ToolSandbox. On the three benchmarks where the policy helped, most of the gain came from the look at calls with the evidence cue. In a post hoc comparison on ToolSandbox, this look scored 8.0 points [4.7, 11.4] above the same look without the cue.

\paragraph{On $\tau$-bench retail, no deployable policy helped reliably.}
On the retail test tasks, a stop check at every reply changed success by +0.3 points (97.5\% interval [$-$4.1, 4.8]). In a post hoc classification, only 13.2\% of baseline episodes ended with a required write missing, the failure a stop check can fix (Appendix~\ref{app:protocol}). With a stronger simulated user, Qwen3-32B, the stop check lowered success by 5.8 points (Appendix~\ref{app:protocol}).

\takeaway{On BFCL, the policy built from these findings raised task success, also in two reruns, and most of the gain came from checking replies rather than calls. Without modification, the same policy also raised the official score on ToolSandbox and on two $\tau^2$-bench domains, although not reliably on retail.}

%% file: tables/main_online.tex
\begin{table}[t]
\centering
\footnotesize
\setlength{\tabcolsep}{3pt}
\begin{tabular}{@{}lrr@{}}
\toprule
Policy & Success (\%) & Tokens (k) \\
\midrule
No second look & 18.1 & 0.5 \\
\midrule
Best existing check (GATS) & 20.3 & 6.2 \\
SRI, at the decision to stop & 23.9 & 0.8 \\
\midrule
Look at every call & 21.4 & 3.3 \\
\quad + stop check & 35.4 & 5.4 \\
\quad + evidence cue (our policy) & 39.3 & 5.1 \\
Stop check alone & 31.0 & 2.3 \\
\midrule
Thinking agent & 39.1 & 5.7 \\
\quad + stop check & 45.4 & 7.9 \\
\bottomrule
\end{tabular}
\caption{On BFCL, the policy built from \S\ref{sec:where} and \S\ref{sec:what} more than doubled Qwen3-8B's success, while existing checks at calls added little. Task success (\%) on the 320 held-out entries and thousands of tokens per entry; indented rows add one component at a time. GATS~\citep{zhang2026gecko} is the best of seven existing checks at calls, and SRI~\citep{zhao2026calibration} acts at the decision to stop.}
\label{tab:policy}
\end{table}

%% file: sections/07_discussion.tex
\section{Discussion}
\label{sec:discussion}

\begin{figure}[t]
\centering
\includegraphics[width=\columnwidth]{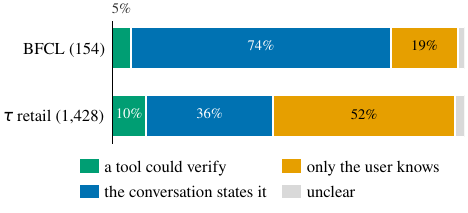}
\caption{When a wrong call runs without an error, the information that reveals it is rarely one a tool could verify. Post hoc classification of Qwen3-8B's wrong calls that would run without an error: 154 on BFCL and 1{,}428 writes on $\tau$-bench.}
\label{fig:silent}
\end{figure}

\paragraph{Implications for tool design.}
Tools should state which argument or prerequisite makes them reject a call. At rejected BFCL calls, the dry run's error helped three models (\S\ref{sec:what}), and a dry run or a validation mode is one way to return this error before a call executes. We have less evidence that the error must be shown before execution, because on BFCL showing it only after the rejected call had executed did not lead to a detectably different result (Appendix~\ref{app:intervals}).

When a wrong call runs without an error, no message points to the mistake, as with silent tool failures \citep{sun2024toolsfail,panthi2026outcome}. A tool could have verified the violated rule for only 5\% of these calls on BFCL and 10\% on $\tau$-bench (Figure~\ref{fig:silent}). For the rest, the right value is in the conversation or known only to the user, so the tool alone cannot catch the error. Retail tools that enforced the verifiable rules also rejected correct writes and lowered success there by 15.8 points [8.1, 28.5] (Appendix~\ref{app:tv}). A Qwen3-32B checker that compares each call with the conversation helped on $\tau$-bench but not detectably at would-be first errors on BFCL, even though the conversation states the right value for 74\% of those calls (Appendix~\ref{app:rg}).

\paragraph{Implications for checks and evaluation.}
Our results suggest four rules for checks before execution (Table~\ref{tab:rules} in Appendix~\ref{app:protocol}):
\begin{itemize}[leftmargin=*,nosep]
\item \textbf{Without thinking, look at every call.} On BFCL, a look at every call did as well as a look at only the wrong calls, and looks chosen by a hidden-state probe did no better than random ones.
\item \textbf{Look at replies that would end the turn.} This helped with and without thinking, and for Qwen3-8B added content gained nothing detected.
\item \textbf{At rejected calls, show the dry run's error.}
\item \textbf{Give correctness feedback only when the wrong calls are known exactly.} At the labeled wrong calls, it beat the same feedback at calls a hidden-state probe predicted to be wrong by 4.7 points [1.6, 8.2].
\end{itemize}
On $\tau$-bench, timing mattered and correctness feedback at the exact wrong calls helped, but neither the stop check nor the dry run's error did (Appendix~\ref{app:protocol}). Evaluations of checks should therefore report rejected calls separately, since deployable information helped mainly there, use more than one benchmark and measure final task success.

%% file: sections/07_conclusion.tex
\section{Conclusion}

Our results separate the opportunity to reconsider a decision from the information needed to fix it. A second look helps before the first error and far less after it, but finding the wrong calls is not enough. On BFCL, a plain look at exactly those calls added 3.0 points of task success, whereas gold actions there added 38.9. What the look shows decides whether it helps. The dry run's error helped three models at rejected calls, but no deployable cue we tested helped reliably across models at would-be first errors. Online, a policy built from these findings raised Qwen3-8B's BFCL success from 18.1\% to 39.3\%, mostly by checking replies that would end the turn. Without modification, the same policy also raised the official score on ToolSandbox and on two $\tau^2$-bench domains, although not reliably on retail. Tools should therefore state which argument or prerequisite makes them reject a call, for instance through a dry run, and checks should be judged by where they look, what they show and whether the task succeeds.

%% file: sections/07_limitations.tex
\section*{Limitations}

\paragraph{Scope.}
Our agents are open-weight models of up to 32B parameters that propose actions without thinking. For an agent that thinks before every action, looks at every proposed call added no detected gain, and we did not measure at matched states what such an agent needs to be shown. Learned critics that localize ungrounded arguments \citep{vijayvargiya2026latent} or name error types \citep{hamad2025toolcritic} remain untested. A dry run needs an environment that can be copied, and we did not test tools with external side effects. Our results for existing checks concern our adaptations in one harness, not the original methods in their own settings (Appendix~\ref{app:policies}). The headline online gain was measured on BFCL entries whose analyses shaped the policy, and no untouched split remained for its replication, which used the development entries, where the probes were trained and the second-look design was fixed (\S\ref{sec:setup}). ToolSandbox and $\tau^2$ telecom played no part in its design, but on these benchmarks we ran only one agent, Qwen3-8B, and we used an open-weight simulated user instead of the benchmarks' default user model.

\paragraph{Benchmarks.}
Our design needs environments that can be copied and gold actions for every step, which excludes most web and software environments. Checking replies that would end the turn and showing the dry run's error helped on BFCL but not on $\tau$-bench retail, and the full policy did not help reliably on retail in either version of $\tau$-bench. We could not attribute this difference to the domain, its policies, its confirmation rules or its users. The $\tau$-bench results rest on open-weight user simulators, and the stop check's effect changed with the simulator.

\paragraph{Measurement.}
Our labels compare each proposed call with the remaining gold actions, so a task completed along another route can contain calls marked as wrong. Task success itself never uses the labels. Because BFCL's entry-level score cannot change once a turn has failed, it limits how large any effect after the first error can be, and we therefore also report current-turn success in Table~\ref{tab:curturn}. The randomized effects are effects of one look and do not add up to the value of a policy. Most comparisons rest on two to six runs per policy, and planned tests on 57 to 311 matched states could miss gains of about ten points. The analysis of the thinking agent's reasoning is exploratory and relies on one LLM coder with moderate agreement (Appendix~\ref{app:behavior}).

%% file: sections/A_appendix.tex
\section{Setup Details}
\label{app:setup}

\input{tables/benchmarks}

The appendices give the setup needed to reproduce the study (Appendix~\ref{app:setup}), further results for \S\ref{sec:where}--\S\ref{sec:online} (Appendices~\ref{app:where}--\ref{app:online}), the interaction protocol (Appendix~\ref{app:protocol}), the two BFCL evaluation rules (Appendix~\ref{app:checkers}), the planned comparisons not run (Appendix~\ref{sec:app-notrun}), the additional planned experiments (Appendix~\ref{app:overnight}) and intervals for estimates in the main text (Appendix~\ref{app:intervals}).

\subsection{Proposed actions and reconsideration}
\label{app:setup-agent}

\paragraph{Why second looks run in thinking mode.} We fixed this design on BFCL development data: among 206 wrong calls that Qwen3-8B proposed after a gold-consistent history, a non-thinking second look replaced 15.0\% with an action our labels accept and a thinking one 25.6\%.

The agent proposes actions greedily in non-thinking mode with at most 512 tokens. A second look quotes the proposed action in a new user message. Its fixed instruction says the proposed action has not been executed, asks for only the correct next action, and permits keeping the proposed action, changing a tool or argument, or asking the user for missing information. The second look uses thinking mode at temperature 0.6, top-$p$ 0.95, top-$k$ 20, and at most 4{,}096 tokens. An unparsed final action or a prompt that does not fit in the context window leaves the proposed action unchanged. Only the executed action enters the history. Correctness feedback prepends ``This call is incorrect.'' to this instruction. All agents receive the same instruction text, rendered with their respective chat templates.

\subsection{Environments}
\label{app:setup-env}

\citet{cuadron2025saber} correct 18 retail and 24 airline gold annotations; we keep the original tasks for comparability and treat airline results as descriptive. \citet{cuadron2025saber} also find under-specified instructions in 53 retail and 31 airline test tasks of $\tau$-bench.

BFCL removed the irrelevance rule when it added its response check,\footnote{BFCL changelog, entry of 30 October 2024, pull requests 725 and 733.} and the official evaluation used for published results since then skips turns whose gold contains no call. We report this official evaluation as the primary criterion and keep the earlier V3 rule as a secondary one, because the skipped turns test whether the agent refrains from calling when a function or parameter is missing \citep{zhao2026calibration}. An audit of tool-calling benchmarks also found that BFCL V4's official evaluator sometimes disagrees with expert judgments \citep{bhat2026validity}; reporting both criteria shows which conclusions depend on the evaluator. $\tau$-bench's own implementation leaves the user's temperature at the API default; we set it to 0.

BFCL has four multi-turn categories with 200 entries each: base, missing function, missing parameter, and long context. Entries with the same index vary one scenario. We split by scenario into 480 training entries, which are the development entries, and 160 validation and 160 test entries; the validation and test entries form the 320 held-out entries of \S\ref{sec:setup-env}. The agent takes at most 20 steps per user turn; a text reply ends the turn, and an entry succeeds only if every turn passes the state and response checks. $\tau$ retail has 500 training, 115 test, and 20 development tasks. The training tasks are synthetic and name the order to act on; none requires the agent to report information in its replies, whereas 37 of the human-written test tasks do. Our user simulator is Qwen3-14B, with $\tau$-bench's user instructions, in non-thinking mode at temperature 0, and it answers every reply; the retail policy requires the user's explicit confirmation before a write. The agent issues one tool call per step for at most 30 steps; a transfer to a human agent or the simulated user's ending the conversation also ends the episode. The $\tau$ reward compares the final database with the gold-action database and checks required reply content. Four retail collection runs replace the user simulator with Gemma-4-12B-it.

We use open-weight models because some checks read the agent's hidden states and our designs need thousands of runs from saved states. Our Qwen3-4B, 8B, 14B, and 32B \citep{yang2025qwen3} and Gemma-4-12B-it \citep{gemmateam2026gemma4} agents are served locally with vLLM \citep{kwon2023vllm}. All runs used up to four NVIDIA RTX PRO 6000 Blackwell GPUs with 96 GB each; the runs recorded by our job queue alone took about 570 GPU-hours. BFCL's evaluation code is released under the Apache 2.0 license, $\tau$-bench and $\tau^2$-bench under MIT, the Qwen3 models and Gemma-4-12B-it under Apache 2.0, and Act-onomy's code under MIT and its codebook under CC BY 4.0. We use all of them for research, as their licenses intend; the benchmarks' users and records are synthetic.

\subsection{Benchmark survey}
\label{app:benchmarks}

For Table~\ref{tab:benchmarks} we listed the benchmarks on which each related paper on checks and agent errors evaluates and judged each requirement from the benchmark's own paper, or its released code where the paper is silent. An environment counts as copyable (R2) when its state lives in the program and can be copied or restored, as for BFCL's API classes and $\tau$-bench's databases; replay or a reset to the start counts in part. Gold actions (R3) count in part when they cover only some steps, such as one reference program per task in AppWorld, a final patch in SWE-bench Verified, or expert demonstrations in WebShop and ALFWorld; ToolSandbox \citep{lu2025toolsandbox} and ACEBench's agent tasks \citep{chen2025acebench}, which no related paper used, give milestones or a reference call process. We use BFCL's multi-turn categories from its V4 release, the \texttt{bfcl-eval} package of 23 March 2026; its web-search and memory categories have no gold actions for every step. In the $\tau^2$-bench release we use, commit 5bfa7e3, the retail reward combines the database check with natural-language assertions judged by a language model, and 40 of its 114 tasks have non-empty assertions; telecom tasks are scored on a state that both the agent and the simulated user change.

\subsection{Labels}
\label{app:labels}
A would-be first error is defined before execution, whatever the outcome: it is a mismatch with the gold path, not necessarily an unrecoverable failure, unlike a decisive error \citep{zhang2025whowhen} or a pivotal mistake \citep{he2026pivotopd}, which are identified in hindsight in failed runs. Whether an agent recovers from a rejected call depends on the agent (Appendix~\ref{app:overnight}, E3). On BFCL a premature text reply is a missed tool call in the terms of \citet{zhao2026calibration}.

\paragraph{Labels on BFCL.} A proposed call is labeled by executing it on a copy of the current environment and comparing it with the gold calls that remain in the current turn. A call is correct if it has the same result and leaves the same state as a remaining gold call that may legally be executed at this point, that is, one that commutes with the gold calls before it. A read-only call that changes no state, raises no error, and does not share its function name with a remaining gold call also counts as correct. A call that matches no remaining gold call, returns an error and leaves the state unchanged is a rejected call, a no-op; this includes calls to a function that does not exist and calls with missing or unexpected arguments. A call in a turn whose gold is empty is wrong only if it changes the state. A text reply is correct only if no gold call remains, and a proposed action is correct only if all of its calls are correct. Under the official evaluation, on the randomized runs of \S\ref{sec:where-helps}, these labels and the evaluation agree on the first failing turn, or that there is none, in 95.3\% of Qwen3-8B's 12{,}000 rollouts and in 87.7\% to 96.4\% across the five agents. The earlier labels of our analysis plans counted rejected calls as errors (Table~\ref{tab:value}).

\paragraph{Labels on $\tau$-bench.} The synthetic training tasks list only gold writes; the test tasks also list reads, 400 of the 582 retail gold actions, which we ignore because the reward depends only on writes and required outputs. Read-only tools never change a label; every other tool, including the transfer to a human agent, counts as a write. Before each proposed write we rebuild the database by replaying the actions executed so far; the tools are deterministic. An executed write that runs without an error and matches a remaining gold write, with the same tool and arguments and list values compared as multisets, consumes that gold write. An executed write that runs without an error and matches no remaining gold write is the first error. A proposed write that matches no remaining gold write is dry-run on a copy of the database: if it would run without an error, it is a would-be first error; if it would return an error, it changes nothing and is a rejected call. These replay-based labels replaced an earlier version that counted rejected writes as errors. The change was made after the first results had been seen.

\subsection{Randomized collection}
\label{app:collection}

On $\tau$-bench every run uses $p=0.5$. On BFCL, Qwen3-8B is run at $p \in \{0.1, 0.18, 0.3, 0.5, 0.7, 0.9\}$ and the other agents at $p=0.5$; later Qwen3-8B runs, six at $p=0.068$ made as a rate-matched control for a deployable policy and four with correctness feedback, are not included, because the set of runs was fixed in advance.

For a run $r$ and label $c$, let $\bar{y}^{1}_{rc}$ and $\bar{y}^{0}_{rc}$ be mean task success for decisions whose coins were 1 and 0, and let $n^{1}_{rc}$ and $n^{0}_{rc}$ be their counts. We use the precision-weighted within-run estimator
\begin{gather*}
\hat{\Delta}_c=\frac{\sum_r w_{rc}(\bar{y}^{1}_{rc}-\bar{y}^{0}_{rc})}{\sum_r w_{rc}},
\qquad w_{rc}=\frac{n^{1}_{rc}n^{0}_{rc}}{n^{1}_{rc}+n^{0}_{rc}}.
\end{gather*}
Stratifying by run prevents different trigger rates, splits, or seeds from being mixed. The label is fixed before its independent coin, so $\hat{\Delta}_c$ estimates the effect of one look at a call with label $c$, averaged over histories produced by earlier coins and over later coins. On $\tau^2$-bench, a planned Qwen3-8B replication uses $p=0.5$ with four runs per domain, the $\tau$ label rule and $\tau^2$ action matching; its estimator pools runs in a difference of means, and Appendix~\ref{app:outcomes} reports its results.

\subsection{Oracle interventions}
\label{app:oracle}

\paragraph{Gold actions.} On $\tau$-bench the substitute is the remaining gold write with the proposed write's tool name and the most equal arguments; if no remaining gold write uses that tool, it is the first remaining gold write; if no gold write remains, it is a fixed refusal message. On BFCL the substitute is the first remaining gold call of the turn that the labeler accepts from the current state, and whenever a gold call remained, one was accepted; if no gold call remains, it is a fixed message asking the user to confirm the details or supply the missing information. The substitute enters the conversation history as the agent's own action.

\paragraph{$\tau$-bench: replay from saved states.} We take the 3{,}000 episodes of six base runs of Qwen3-8B on the 500 training tasks, find the first wrong write in each of the 860 episodes that have one, and rebuild the exact state before it. From that state the episode is continued to the end once under each arm and once under a control arm that executes the proposed write unchanged, with the same greedy agent and the same user simulator; the reference gain of an arm is the mean difference over all 3{,}000 episodes.

\paragraph{BFCL: oracle runs.} On BFCL the user turns are fixed and the agent proposes actions greedily, so an oracle arm behaves like the base agent until its first wrong proposed call. We therefore run each arm online on the 320 validation and test entries, three times for the second-look arms and once for the gold-action arms, and compare it with the mean of two base runs made on different days. Batched greedy decoding is not bit-reproducible: the two base runs take identical actions in 275 of the 320 entries. The reference gain of an arm is the mean over entries of the difference in task success.

\subsection{Deployable policies and existing methods}
\label{app:policies}

\paragraph{Ours.} Always-on second looks give the same second look at every proposed call; the random online trigger fires with probability 0.18 and uses correctness feedback on $\tau$ retail. The error gate fires when a linear probe on the proposed call's final hidden state predicts an error; it was not part of the planned comparison. The triage gate also uses a probe at the last prompt token for whether the history remains gold-consistent.

On BFCL, the error probe is trained on proposed calls written after gold-history prefixes of the training scenarios. On held-out test-scenario proposed calls from gold-consistent histories, the probe at the end of a complete call has AUROC 0.884 for our wrong-call label, compared with 0.789 for mean token entropy. Its threshold is the 80th percentile of its scores on such proposed calls from the validation scenarios, which are half of the held-out entries; online it fires on 18.3\% of proposed calls. The two triage probes are trained on randomized runs of the training scenarios on BFCL or the training tasks on $\tau$ retail, and their threshold is set on those data to fire on 18\% of proposed calls. On $\tau$ retail the probes are cross-fitted: tasks of each half of the training users are gated by probes fitted on the other half. Online, triage fires on 21.1\% of proposed calls on BFCL and on 19.4\%, or 20.7\% with correctness feedback, on $\tau$ retail.

\paragraph{Existing methods.} TwinCheck's three trace rules, twin construction, and two-order pairwise judge are re-implemented from the paper \citep{dai2026twincheck}. GATS is run with its official code within its own harness\footnote{\texttt{github.com/camel-ai/gecko}, commit 1f56079.} and as a per-call adaptation inside our harness with a perfect simulator, in which each candidate call is dry-run on a copy of the real environment and judged by the agent itself, which revises the call after a negative judgment. The original refines whole simulated trajectories and prepends the successful plan to the user's request, so our per-call adaptation deviates from the original method \citep{zhang2026gecko}. Reinforced Agent uses the paper's reviewer prompts and returns feedback as a system message \citep{ta2026reinforced}; in a second variant, Qwen3-14B reviews each call and flags it for our second look. For SABER we run its mutating-action check as the trigger for our second look, its targeted reflection, and, on $\tau$-bench, its verification with the user; its prompts are not given in the paper and its anonymous repository is no longer available, so we wrote them from the paper's description, and we omit its context cleaning \citep{cuadron2025saber}. An uncertainty gate applies our second look when the negative log-likelihood of the greedy proposed call \citep{ye2026uqfc} exceeds a threshold set on training proposed calls to fire on 21.1\% of them, the online rate of triage. These are the seven checks of Table~\ref{tab:online}. SRI \citep{zhao2026calibration} is listed separately because it acts at the decision to stop. We use its retry template verbatim: at the first emission of a user turn from which no tool call parses, the halting reply is removed, the user's requests and the executed calls with their results, cut to the last 2{,}400 characters in place of the paper's unreleased state extractor, are appended together with the paper's decision rule, and the agent is re-queried once in its own non-thinking mode. The paper applies SRI where the gold action is a call; we fire it at every such emission, so that it reads no gold.

\subsection{Outcomes}
\label{app:outcomes}

\paragraph{Planned tests.} Five primary tests, whose hypotheses and analyses were pre-specified in time-stamped documents before the runs, form the confirmatory family and are adjusted with Holm's procedure: the effect at would-be first errors, whose labels were fixed after an exploratory analysis of Qwen3-8B on BFCL; the stop check added to always-on second looks; the stop check against the same trigger without its content; oracle information at matched states, scored by whether the call was fixed; and the evidence cue online. Every test in this family whose interval excludes zero remains significant after the adjustment; of its 17 estimates, 14 support their hypotheses, and the three that do not are the effect at would-be first errors for Qwen3-4B and Gemma on $\tau$ retail and the stop check's content over the same trigger without it. Later planned experiments, including the same comparison scored by task success, adjust their own primary tests with Bonferroni's procedure. Table~\ref{tab:overnight} lists the additional planned experiments. The remaining planned primary tests and their outcomes are: an early rule that looks only at the first two proposed calls of an entry while no call has returned an error, against the stop check alone (+0.7, 97.5\% interval [$-$2.6, 4.2]) and against always-on second looks with the stop check ($-$3.7 [$-$7.6, $-$0.4]); the evidence cue against showing the error only after execution (+2.2 [$-$0.3, 4.9]); at perfect timing, a deployable cue against a plain look, admissible values on synthetic $\tau$ retail tasks (+1.6 [0.7, 2.7]) and provenance on BFCL under the V3 rule ($-$2.2 [$-$5.3, 0.4]), and the difference between their oracle and online gains (+1.6 [$-$0.8, 4.1] and $-$0.2 [$-$1.2, 0.8]); the $\tau$ ladder for Gemma, true against wrong type (+0.6 [$-$0.1, 1.5]) and gold hint against true type (+2.0 [0.6, 3.8]); triage with correctness feedback against triage alone on 635 $\tau$ retail tasks ($-$0.1 [$-$2.0, 1.9]); and the randomized second looks on $\tau^2$-bench, at would-be first errors +5.3 [$-$4.4, 15.7] on retail and +16.2 [6.2, 29.3] on airline. A script recomputes every number in the paper from the result files, and the experiments added after the main results were re-aggregated from their raw runs by a second, independent analysis.

\section{Additional Results for \S\ref{sec:where}}
\label{app:where}

\input{tables/where_value}

\paragraph{Held-out entries, the thinking agent, and correct proposed calls.} On the held-out entries alone, the effect at would-be first errors stays above zero for all five agents (+10.7 to +15.3); under the earlier labels, it did so for three of the five. For the thinking agent, a second look at a would-be first error adds +4.9 [0.5, 9.4], against +10.4 for Qwen3-8B without thinking, and a second look at a correct proposed call changes success by $-$2.4 [$-$4.7, 0.0]. Under the earlier labels, the first of these effects was not detected (+1.7 [$-$2.3, 5.7]), whereas the planned test under the V3 rule was supported (+3.6 [0.8, 6.4]). A second look at a correct proposed call does no detected harm in any pair of Table~\ref{tab:value}, including Qwen3-14B on BFCL at $-$1.9 [$-$3.8, 0.1].

\paragraph{Perfect timing on $\tau$-bench.} On the $\tau$ retail test tasks, a plain second look at exactly the wrong writes, the same with correctness feedback, and replacing them with gold actions add +2.0 [0.5, 3.8], +3.0 [1.1, 5.2] and +32.0 points.

\section{Behavior Before a Decision: An Exploratory Analysis}
\label{app:behavior}

\begin{figure*}[t]
\centering
\includegraphics[width=0.92\textwidth]{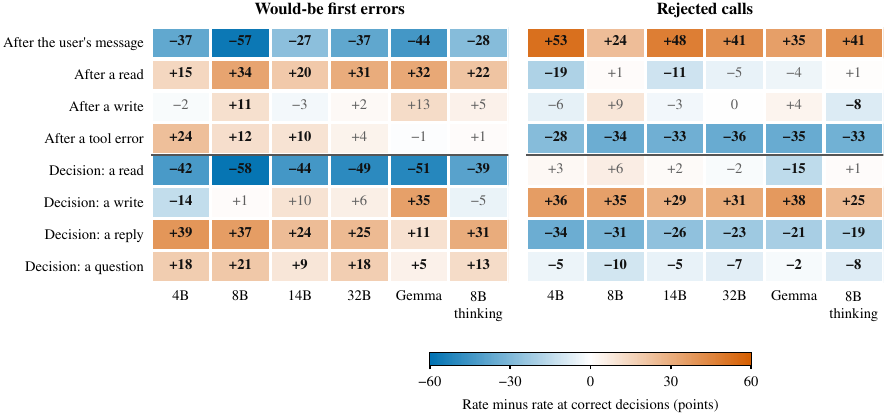}
\caption{Would-be first errors and rejected calls occur in opposite positions. Rate of each feature at would-be first errors (left) or rejected calls (right) minus at correct decisions in the same turn, in points, for six BFCL agents; bold: the 95\% interval excludes zero. Post hoc.}
\label{fig:behavior}
\end{figure*}

Following the multi-view analysis of tutoring dialogue by \citet{naim2025edm}, we describe each decision on a gold-consistent history from three views. \emph{Action events} are the observable steps before the decision: the user's message, a read, a write, a reply, a question to the user, or a tool error. \emph{Argument provenance} records whether each argument value appears in a user message, in an earlier tool output, or nowhere (\S\ref{sec:setup-cues}). \emph{Thought behaviors} describe what the thinking agent's reasoning does before the decision, coded with the Act-onomy codebook \citep{gao2026actonomy}.

\paragraph{Event sequences.} For every decision on the gold path in the randomized runs, we take the last one to three events and the decision's type and compare would-be first errors and rejected calls with correct decisions, estimating presence-rate differences within (task, turn) cells with scenario-cluster bootstrap intervals and a Benjamini--Hochberg adjustment; patterns were selected on the development entries and tested on the held-out entries. Figure~\ref{fig:behavior} shows a fixed set of features for six agents. Rejected calls occurred right after the user's message more often than correct decisions in the same turn (by 24 to 53 points) and rarely right after another tool error (28 to 36 points less). On $\tau$-bench, would-be first errors were writes right after the user's message (+61 on the test tasks, +39 on the synthetic tasks), whereas patterns involving earlier reads did not carry over from the synthetic to the test tasks.

\paragraph{Where a look pays off.} In the randomized runs of five agents, a look at writes with an argument value that no message or tool output supplies, which we call unsourced writes, paid off more than a look at other calls on the gold path (+4.2 [0.4, 8.1] on the held-out entries); this contrast was chosen after seeing the data. A planned replication on 39 new randomized runs of Qwen3-8B, Qwen3-14B and Gemma, with new seeds in an isolated environment, did not detect it (+2.9 [$-$0.2, 6.4]; per agent $-$0.2, +4.6 and +3.9). Two further planned tests used such patterns as online triggers (Table~\ref{tab:overnight}, M). For the thinking agent, a look only at writes changed success by +1.6 [$-$1.2, 4.4] relative to a look at every call, with 43\% fewer looks, and stayed 3.3 points below perfect timing ([$-$6.2, $-$0.7]). Without thinking, a look only at writes with such values used 18\% of the looks and changed success by $-$3.3 [$-$6.8, 0.2], so the planned margin of 3 points was not met.

\input{tables/thoughts}

\paragraph{Thought behaviors.} We coded the thinking agent's reasoning in the runs that looked only at writes, following Act-onomy's trace-analyst procedure verbatim: its stage-3 instructions, its codebook of 10 groups, 46 subgroups and 158 leaf actions with its annotation guidelines, and its reference annotation; each code is a verbatim quote mapped to a (group, subgroup, leaf) triple, and coders may add a leaf where none fits. A local Qwen3-235B-A22B coder did not reach the planned agreement with the reference passes, with $\kappa$ 0.22 against 0.67 between two independent Claude Opus 5.5 passes on 100 thoughts, so Claude coded a stratified sample: 300 thoughts before would-be first errors, each paired with a thought before a correct decision in the same task turn, 150 before rejected calls and 150 second looks. The API's safeguards stopped several coding sessions, leaving 846 of the 900 thoughts coded, 93--97\% per stratum. A second pass on 85 of them agreed with $\kappa$ 0.53 averaged over groups; Table~\ref{tab:thoughts} reports $\kappa$ and Gwet's AC1 \citep{gwet2008ac1}. Because would-be first errors are mostly replies and questions whereas the paired correct decisions are mostly reads and writes, we compare within decision types (post hoc). Before wrong writes, the agent's reasoning less often included planning and reflection and more often evaluation, mostly evaluating without ground truth, and deciding. Before premature replies and questions, it more often included reflection. Evaluate, the largest group difference before wrong writes, agreed only moderately between passes ($\kappa$ 0.48). These are descriptive associations in one agent's reasoning.

\section{Additional Results for \S\ref{sec:what}}
\label{app:what}
\label{app:info}

\input{tables/stop_main}

\begin{figure}[t]
\centering
\includegraphics[width=\columnwidth]{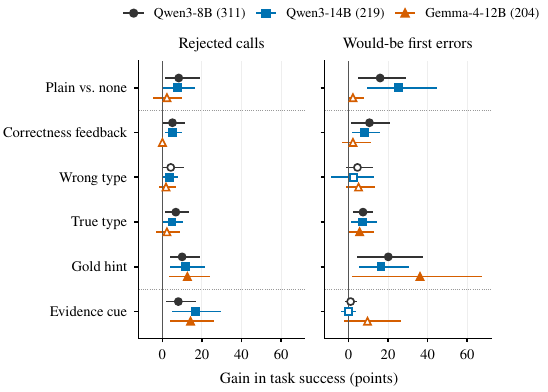}
\caption{Oracle information and, at rejected calls, the evidence cue raise task success for three agents of two families. First row: a plain second look minus none; other rows: each cue minus a plain look, at the matched BFCL states. Open markers: the 95\% interval includes zero.}
\label{fig:ladder}
\end{figure}

\paragraph{The dry run's error against the gold hint (post hoc).} At the 157, 152 and 145 rejected calls among the matched states of Qwen3-8B, Qwen3-14B and Gemma-4-12B, task success with the evidence cue against the gold hint is $-$1.7 [$-$4.7, 0.7], +3.7 [$-$2.4, 12.5] and +0.9 [$-$4.5, 7.0]. At the 154, 67 and 59 would-be first errors, the gold hint exceeds the evidence cue by 18.2 [4.4, 34.8], 14.4 [3.2, 28.1] and 26.6 [$-$1.2, 54.3] points. These comparisons were chosen after the planned results were in.

\paragraph{What the stop check must show, further controls.}
When proposed calls also receive provenance, the stop check again adds no detected gain over the plain second look ($-$0.5, 97.5\% interval [$-$2.9, 2.1]), and provenance with the plain second look outperforms always-on second looks at every proposed call without any check of the reply by +14.7 points (97.5\% interval [8.3, 21.5]). For Gemma, the stop check alone again showed no detected gain over the plain second look (+1.2 [$-$0.9, 3.6]), but with provenance on proposed calls its wording added +2.8 [0.7, 5.1], so the absence of a content effect does not hold for every agent.

\paragraph{Read-only queries and tool documentation.} In planned tests, offering or requiring up to three read-only queries before the final action, with or without the evidence cue, and showing the tool's documentation added no detected gain at the 311 states.

\section{Additional Results for \S\ref{sec:online}}
\label{app:online}

\input{tables/online_main}

\paragraph{The evidence cue on $\tau$-bench.} Adding the evidence cue to always-on second looks with the stop check changed success by $-$2.3 points [$-$7.3, 3.2]; its dry run returned an error at none of the 179 would-be first errors it met, as expected for writes that would run without an error.

\paragraph{The thinking agent.} The thinking agent, which thinks before every action, is a stronger and more expensive baseline that we report as a reference. Our policy's difference from it, +0.3 [$-$4.7, 5.2] (V3: $-$1.0 [$-$6.1, 4.0]), was not detected, and the interval is too wide to call the two equivalent. Against the thinking agent with the stop check, our policy scored 6.1 points lower ([$-$10.7, $-$1.6]; V3: 3.5 points lower, [$-$7.8, 0.7]). For the thinking agent, the stop check added +6.4 [2.6, 10.3]; under the V3 rule, its planned test was not supported (+2.5 [$-$1.0, 6.1]). Second looks at every proposed call did not add to the thinking agent with the stop check: $-$2.1 [$-$5.4, 1.1] with the evidence cue (planned under V3: $-$1.4 [$-$4.2, 1.4]) and $-$2.7 [$-$5.7, 0.2] without it.

\section{Interaction Protocol and Error Visibility}
\label{app:protocol}

\input{tables/rules}

BFCL's scripted user never answers a reply, and many wrong calls return an error when executed. Our responsive BFCL user answers at most once per turn, mostly to let the agent continue, and occasionally invents a value, in 18 of 11{,}945 answers. All analyses in this section were added after the main results and use the labels of \S\ref{sec:setup-states}. When a simulated user could answer the agent's turn-ending replies, it answered 14\% to 27\% of them, and the stop check's gain over always-on second looks was +12.2 [7.1, 17.6], against +14.0 with the scripted user (difference $-$1.8 [$-$6.0, 2.3], not detected).

\paragraph{Coding of premature replies.} The 1{,}200 premature replies that were the first error in runs without a second look were coded by an LLM annotator, Claude Opus 5.5, following a written codebook with a priority order: the reply claims that a still-missing operation was done or reports a value that no tool returned; asks to confirm, or offers to perform, an operation the user requested; asks for information or for what to do next; announces a next step without taking it; reports a problem or asks the user to act; or none of these. The annotator saw the user message, the reply and the gold calls still missing. For Qwen3-8B, 70\% of premature replies hand the turn back and 12\% claim an operation that was not done or report a value that no tool returned.

\paragraph{A stronger simulated user (planned).} We repeated the $\tau$ stop-check test with Qwen3-32B as the simulated user, everything else unchanged and three runs per arm. The stop check lowered success from 26.4\% to 20.6\% ($-$5.8 [$-$11.2, $-$0.6]); the plan anticipated a gain or no detected effect, so this loss is an unplanned direction. Base success did not differ reliably between the two users (26.4\% and 24.3\%, +2.0, approximate interval [$-$4.7, 8.7]), although the three base runs with the 32B user varied (22.6\%, 33.0\% and 23.5\%). Keywords of the stop check's own text appeared in 26.9\% of the replies sent under the stop check, against 16.2\% with the 14B user. We do not attribute the loss to any of these differences.

\paragraph{How $\tau$ episodes fail.} In a post hoc classification of Qwen3-8B's six runs per domain without a second look, an episode failed by executing a wrong write or an unneeded transfer to a human agent in 46.2\% of retail and 64.7\% of airline test episodes, and ended with a required write missing, the failure a stop check can act on, in only 13.2\% and 11.3\%; others reached the step limit (14.6\% and 8.0\%). On BFCL, premature replies are 40\% to 73\% of the first errors of four agents, and 55\% to 70\% of them hand the turn back. We therefore did not repeat the stop check on the 50 airline tasks, where a gain of this size could not be detected. On retail, the stop check at every reply changed this mix: it cut episodes that ended with a required write missing by 7.2 points [3.3, 11.1] and episodes that reached the step limit by 8.6 [4.6, 12.3], but episodes with a wrong write rose by 7.5 [1.5, 13.6] and those with an unneeded transfer to a human agent by 7.2 [3.6, 11.0].

\paragraph{What reveals a wrong call that runs without an error (post hoc).}\label{app:silent} We classified Qwen3-8B's wrong calls that would run without an error by where the information that shows them wrong is available, with classes and rules fixed before labeling: a rule that the tool could verify from its arguments, documentation or policy and its state (V); the user's explicit statements, which the call contradicts (C); or only the user's intent (I). On BFCL, two independent annotation passes by Claude Opus 5.5 labeled the 154 matched states with agreement 97.4\% and Cohen's $\kappa$ 0.94, and we adjudicated the four disagreements. The shares were V 5.2\% [0.0, 16.6], all a documented tag format; C 74.0\% [55.9, 90.5], such as an optional setting the user did not ask for or a message the user gave verbatim; I 18.8\% [3.9, 35.3]; unclear 1.9\%. On $\tau$-bench, V was decided by a validator of the three policy rules that a tool can verify and the retail tools do not check: the order belongs to the authenticated user, a changed item differs from the old one, and the item list is not empty. It flags 136 of the 1{,}428 wrong writes that would run without an error (9.5\% [4.8, 15.1]) but also 184 of 1{,}215 correct proposed writes (15.1\%), mostly writes before authentication; for Gemma-4-12B it flags 1.3\%. The other states were labeled C or I on a sample of 100 draws proportional to their number of states, with agreement 80.5\% and $\kappa$ 0.66 and 16 draws adjudicated: C 36.2\% and I 51.6\% of all these writes (approximate intervals [23.7, 48.1] and [40.3, 64.0]), such as cancelling a whole order when the user asked to remove one item (C) or an address the user had not given (I). Three $\tau$ test tasks have a gold action that exchanges an item to the same item, which the policy forbids.

\section{The Two BFCL Evaluation Rules}
\label{app:checkers}

Our plans named BFCL V3's rule as the primary criterion and the official evaluation as a sensitivity analysis. After the results were in, we made the official evaluation primary, because published work reports it. Under the official evaluation, Qwen3-8B's small effect after the first error becomes distinguishable from zero (+0.4 [0.1, 0.9]), as does its effect at would-be first errors on the held-out entries alone, which is +4.1 [$-$0.6, 8.9] under the V3 rule; Qwen3-14B's harm on correct proposed calls under the V3 rule ($-$3.0 [$-$5.3, $-$0.7]) is no longer detected; the equivalence of the probe and a random trigger within two points is no longer supported; the gain under the V3 rule of adding to the stop check a look at an entry's first two proposed calls while no call has returned an error (+3.2 [0.3, 6.5]) is no longer detected; the stop check's gain for the thinking agent and the thinking agent's advantage over our policy become detected; and SRI's gain for Qwen3-14B and the gain of a plain second look at the reply without thinking are detected only under the official evaluation. The planned decisions themselves were made under the V3 rule and are reported as made.

\section{Planned Comparisons Not Run}
\label{sec:app-notrun}

The following planned comparisons were not run, because no result in the paper depends on them. We list them so that the set of planned comparisons is complete.
\begin{itemize}
\item On BFCL, two further existing methods: CRITIC \citep{gou2024critic}, with and without tool feedback, and disagreement-guided strategy routing, proposed for mathematical reasoning \citep{lin2026dsr}, as a gate and in full, with six runs for each of the four variants. Only six-entry test runs were made, and they were not analyzed.
\item On $\tau^2$-bench retail and airline, our ports of Reinforced Agent, of SABER's mutating check, targeted reflection, and verification, and of GATS with a perfect simulator, with four runs each. GATS in its official implementation was also run on $\tau^2$ retail.
\end{itemize}

\section{Additional Planned Experiments}
\label{app:overnight}

\input{tables/overnight}
\input{tables/sensitivity_twitter}

After the main results, we tested further deployable ideas without training (Table~\ref{tab:overnight}). Each was pre-specified before its runs and is reported regardless of outcome. Later online ideas first ran a two-run pilot and received six new runs only if the pilot met a fixed criterion; pilot runs are not pooled with the confirmatory runs. Replications were specified before their Qwen3-8B results, except the own-model memories (R-X6own), which followed R-X6's result on Qwen3-14B, and X8 was run although its pilot was borderline. None of these results changes our conclusions. The mistake memory (X6) shows, for each function in the proposed call, a fixed note with example values on mistakes that Qwen3-8B made with that function in development runs. In a post hoc audit, its gain for Qwen3-8B came from states whose memory examples do not contain the held-out gold value.

\paragraph{Information ablation (E1, E2).} At the matched states of \S\ref{sec:what-calls}, E1 shows only the dry run's error or only the provenance list, and E2 states ``This call is incorrect.'' before the provenance list at the 74 and 32 would-be first errors that provenance flags, against the provenance list alone (Table~\ref{tab:overnight}, C). Where one part is empty, an E1 arm equals the plain second look or the evidence cue, whose runs are reused, so 77 states of Qwen3-8B and 76 of Qwen3-14B received new runs. New runs used the same environment code as the reused runs, in which the state leak below can occur within a process; without TwitterAPI entries, E1's conclusions hold for Qwen3-8B, whereas for Qwen3-14B the provenance list alone also gains (+4.3 [0.6, 9.5], exploratory). Adding the provenance list to the dry run's error changed success by 0.0 points for Qwen3-8B and by $-$0.4 [$-$2.6, 1.6] for Qwen3-14B (95\%). At provenance-flagged correct calls, E2's statement made 12.7\% of Qwen3-14B's samples wrong, against 6.3\% for the provenance list; for Qwen3-8B the shares were 9.7\% and 8.4\%.

\paragraph{Error visibility (E3).} A third planned test continued the rejected-call states in an environment that, from the saved state on, returns \texttt{\{\}} instead of any error output; the state is unchanged, since rejected calls change nothing, and the dry run shows no error there. Suppressing the messages lowered success after an unchecked rejected call for Qwen3-14B but not for Qwen3-8B, whose unchecked rejected calls led to success in 2.5\% of states with the messages shown and 1.3\% without them, and it did not raise the value of a plain second look for either agent (Table~\ref{tab:overnight}, C).

\paragraph{Planned confirmation on new runs (CR).} Three comparisons that were post hoc for Qwen3-8B, and the plain second look at the reply for Qwen3-14B, were repeated as planned tests on new runs, three per policy with seeds not used before, each run file scored in its own process (Table~\ref{tab:overnight}, D). Two primaries are non-inferiority tests with a margin of 3 points, the gain of perfect timing over no second look in the original runs. A second look at every call was not worse than perfect timing by 3 points or more, but under the V3 rule the margin was not met ($-$0.9 [$-$4.2, 2.3]). The test could not confirm that the probe trigger beats random timing at its rate by less than 3 points. Correctness feedback at exactly the wrong calls outperformed the same feedback behind the triage gate. For Qwen3-14B, a plain second look at the reply raised success, and its non-inferiority to the stop check was not confirmed. In secondary contrasts (95\%), a second look at every call outperformed random second looks at the probe's rate by +4.2 [0.4, 7.9], and the stop check raised Qwen3-14B's success by +13.2 [8.0, 18.6].

\paragraph{Who reconsiders (K32).} A further planned test crossed the reconsidering model, Qwen3-8B or Qwen3-32B, with the information shown, a plain second look or the gold hint, at the 311 matched states of \S\ref{sec:what-calls} (Table~\ref{tab:overnight}, E). The Qwen3-32B cells used the Qwen3-8B cells' prompts byte for byte and the same sampling settings, and Qwen3-8B continued every run. Success was 13.4\% and 17.7\% with a plain second look by Qwen3-8B and Qwen3-32B, and 28.4\% and 31.8\% with the gold hint; both planned primaries held. The larger model added +4.3 [0.6, 9.2] without the hint and +3.4 [0.4, 7.2] with it, an interaction of $-$0.9 [$-$5.6, 3.3]; the official evaluation and the V3 rule give the same values at these states.

\paragraph{Tool error design (TE).} A further planned test changed only the error message that the tool returns at the rejected-call states, from the saved state on (Table~\ref{tab:overnight}, F): either the bare notice \texttt{\{"error": "The call failed."\}}, or BFCL's message with one appended sentence that lists the valid values or the limit from the tool's current state, by fixed rules applied to value-not-found and limit errors, at 76 states of Qwen3-8B and 57 of Qwen3-14B. The dry run shows the same message. The bare notice lowered Qwen3-14B's success both after an unchecked call and with a dry-run second look, but not detectably Qwen3-8B's. Appending the valid values added no detected gain to the dry-run look, although after an unchecked call it raised success by 5.3 points [0.7, 11.7] (secondary).

\paragraph{When to look for the thinking agent (TT).} A further planned test repeated CR's non-inferiority comparison for the thinking agent, with three new runs per arm (Table~\ref{tab:overnight}, G). Perfect timing reached 42.1\% and a second look at every call 37.2\%, a difference below zero (V3 rule: $-$5.5 [$-$8.3, $-$2.7]): for this agent, timing mattered. Existing runs without a second look reached 39.1\%. Perfect timing gained +3.0 [0.1, 5.9] over no second look, whereas a second look at every call changed success by $-$1.9 [$-$5.0, 1.1] at 1.7 times the tokens, 9{,}456 against 5{,}670 per entry.

\paragraph{When to look for Gemma and on $\tau$-bench (TW).} Two further planned tests repeated the comparison of a second look at every call with perfect timing, with three new runs per arm (Table~\ref{tab:overnight}, H). For Gemma-4-12B on the held-out BFCL entries, a look at every call reached 50.3\% and perfect timing 45.4\%, meeting the non-inferiority margin and lying above zero (V3 rule: +0.7 [$-$2.5, 4.3]); existing runs without a second look reached 41.6\%. For Qwen3-8B on the 500 synthetic $\tau$ retail tasks, perfect timing, a plain second look at each episode's first wrong write that would run without an error, replayed from the saved state, reached 67.5\% and a look at every call 62.3\%, a difference below zero, while no second look reached 64.1\%: there, too, timing mattered. None of the nine Gemma run files contains the TwitterAPI call sequence of the state leak described below.

\paragraph{Tools that verify the policy (TV).}\label{app:tv} A further planned test added the validator of Appendix~\ref{app:silent} to the $\tau$ retail tools: a write that breaks one of its three rules is rejected with an error that names the rule and the argument (Table~\ref{tab:overnight}, I). It ran at the matched states of the 134 wrong writes of Qwen3-8B that would run without an error and that the validator rejects outside the three tasks whose gold action breaks a rule, and of the 184 correct proposed writes it rejects. Executing the proposed write with the validating tools from the saved state on raised success from 0.7\% to 6.0\%. A second look that showed the validator's error in the evidence cue's dry-run frame reached 7.0\%, against 9.2\% for a plain second look. At the correct writes it rejects, most of them before the user was authenticated, the validating tools lowered success by 15.8 points [8.1, 28.5] without a second look and by 14.5 [4.2, 24.4] with one (95\%). Over all 1{,}428 wrong writes that would run without an error, the gain amounts to 0.5 points.

\paragraph{Replication on the development entries (DR).}\label{app:dr} No untouched BFCL entries remain. The 480 development entries were used to train the probes and to fix the second-look design, and the randomized second looks of \S\ref{sec:where-helps} pooled them with the held-out entries. The matched states and the Shapley split of Appendix~\ref{app:intervals} used only held-out entries, and the policy had never run on the development entries. A planned test ran the policy and no second look on them, three new runs each in the isolated environment of the rerun below (Table~\ref{tab:overnight}, J). The policy raised success from 14.7\% to 39.7\% (+24.9, 95\% interval [19.8, 30.3]; V3 rule: +18.8 [14.6, 23.2]) at 5{,}232 against 481 tokens per entry. Its gain did not differ detectably from the held-out gain of +21.2 (difference +3.7 [$-$4.2, 11.8]).

\paragraph{Rerun in an isolated environment (ISO).}\label{app:iso} Because rollouts shared one process, the state leak described below could have reached an agent through a tool output. A planned rerun gave every held-out entry its own copy of the API modules and repeated four policies with three new seeds each: no second look, a second look at every call, that look with the stop check, and the full policy (Table~\ref{tab:overnight}, K). The policy raised success from 18.5\% to 38.3\% (+19.8, 95\% interval [13.4, 26.0]), 1.4 points below its gain in the shared-process runs ([$-$3.6, 0.9]). The stop check added 15.0 points [10.3, 19.8], against 14.0 in the shared-process runs. The evidence cue added +2.2 [$-$0.8, 5.3], against +4.0 in the shared-process runs, a difference of $-$1.8 [$-$4.9, 1.4]; it added +3.8 [1.0, 6.6] under the V3 rule and +0.6 [$-$2.7, 3.9] without the 56 TwitterAPI entries.

\paragraph{A conversation checker (RG).}\label{app:rg} A further planned test asked a checker model, Qwen3-8B or Qwen3-32B in thinking mode, to compare the proposed call with the user's messages and the tool outputs and to report each argument that contradicts the user or appears nowhere in the conversation, and an action the user did not ask for. The report, or ``OK'', preceded the plain second look, which Qwen3-8B took at the 311 matched states of \S\ref{sec:what-calls} (Table~\ref{tab:overnight}, L). At the 154 would-be first errors (Table~\ref{tab:rq2}), neither planned gain was detected, and the 8B checker stayed 9.3 points below the gold hint ([0.7, 19.0], 95\%). Over all 311 states, the 32B checker added 7.4 points [0.3, 16.7] (secondary). The checkers reported a problem at 66.2\% of the would-be first errors and at 21.0\% and 13.0\% of 200 correct calls for the 8B and 32B checkers, where no harm was detected, $-$2.0 [$-$4.9, 0.6] for the 8B checker, although after the 8B checker's reports 8.8\% of the samples changed the correct call into a wrong one, against 5.3\% after a plain look. On $\tau$-bench (secondary), the checkers changed success by +2.1 [$-$0.2, 4.7] and +3.3 [1.2, 5.5] at 300 wrong writes that would run without an error and by $-$1.8 [$-$4.0, 0.5] and +0.4 [$-$1.4, 2.9] at 150 correct writes.

\paragraph{A state leak in BFCL's environment.}\label{app:leak} BFCL's TwitterAPI defines \texttt{post\_tweet} with mutable default arguments, which \texttt{mention} extends, so in one process a tweet posted without mentions can inherit mentions from earlier tasks. Scoring several run files in one process could therefore flip the three entries of one scenario. We rescored every BFCL result with the API modules reloaded before each check; no conclusion changed, and only Qwen3-32B's effects in Table~\ref{tab:value} and some Qwen3-14B success levels moved, by less than one point. Rollouts and matched-state continuations also executed calls in a shared process. Replaying every run's executed calls in an isolated environment shows that the default changes only when \texttt{mention} extends a tweet posted without mentions, which no gold sequence does: this happened in 29 of 505 online run files and in none of the 22{,}395 matched-state branches, and among the runs behind main-text results only in one run each of SRI and of CR's triage-gate arm, so no other main-text result could have been affected. As a robustness check, Table~\ref{tab:leak} repeats the key results without the 56 entries of the 14 of 80 held-out scenarios whose tools include TwitterAPI (post hoc). Every conclusion holds except two whose intervals widen with the smaller samples while the point estimates barely move: CR's non-inferiority of a look at every call (lower bound $-$3.2 against the margin of $-$3) and TE's two primaries for Qwen3-14B (+9.7 [0.0, 21.5] and +18.3 [$-$0.2, 39.6]); in neither did the leak occur, so the changes reflect the smaller samples.

\section{Intervals for Estimates in the Main Text}
\label{app:intervals}

The main text gives intervals for the planned primary tests and the estimates its claims rest on. The remaining estimates have their intervals in the tables and appendix sections cited there, or below.

\paragraph{\S\ref{sec:where}.} In a comparison outside our planned set, a second look triggered by the hidden-state probe changed task success by +0.7 points and one at random at the same rate by +0.4 (difference +0.3 [$-$1.9, 2.3]). Of the 77.4 points gained by replacing every wrong action on the gold path, the post hoc Shapley split attributes 53.4 [47.0, 60.0] to proposed calls and 24.0 [18.5, 29.3] to premature replies.

\paragraph{\S\ref{sec:what}.} Over the 311 Qwen3-8B states, naming the true error type rather than a wrong one added +2.7 [$-$0.2, 5.6] to task success, which was not detected, although at the single decision it fixed 5.6 more points of calls (98.75\% interval [1.3, 9.9]). On 219 such states of Qwen3-14B, the gold hint added +13.2 to task success over a plain second look (97.5\% interval [6.1, 21.9]) and the evidence cue +16.7 at rejected calls ([4.2, 31.0]), but 0.0 [$-$3.3, 3.2] at would-be first errors. On 204 states of Gemma-4-12B, a second model family, a plain second look added nothing detected over no second look at these argument and order errors (+2.3 [$-$2.2, 7.7]), whereas the gold hint added +19.4 over a plain second look (97.5\% interval [6.2, 35.4]) and the evidence cue +14.3 at rejected calls ([3.3, 27.9]). Consider the 154 would-be first errors of Qwen3-8B. There the evidence cue added +1.1 [$-$1.5, 4.0] to task success, although provenance flags an argument in 74 of the 154 calls, while the gold hint added +20.1 [5.0, 37.1]. The state preview, which shows what the call would change, fixed no more of these calls than a plain second look on BFCL ($-$7.8, 97.5\% interval [$-$18.9, 0.6]) or on the $\tau$ test tasks (+0.6 [$-$1.3, 2.5]), and on BFCL it broke more correct calls (13.7\% against 4.0\%, +9.8 [6.1, 13.6]).

\paragraph{\S\ref{sec:online}.} Of the seven adapted existing checks, the largest gain under the official evaluation was +2.1 [$-$0.5, 4.8]. Under the V3 rule, two variants of GATS gained detectably, GATS itself (+3.4 [0.7, 6.3]) and GATS behind our triage gate (+4.0 [1.5, 6.5]). SRI raised Qwen3-14B's success by +7.4 [1.8, 13.3] and Gemma's by +6.6 [2.8, 10.7]. Over always-on second looks, the stop check added +12.6 [7.7, 17.7] for Qwen3-14B and +5.7 [2.0, 10.1] for Gemma. Under the V3 rule, the plain second look at the reply without thinking changed success by +4.2 [$-$0.6, 9.2] over no second look. A stop check alone raised Qwen3-8B's success to 31.0\% (+12.9 [7.6, 18.6]). The sandbox-free alternative that shows the error only after a rejected call has executed added no detected gain (+1.7, 97.5\% interval [$-$0.3, 3.8]). On the $\tau$ retail test tasks, the stop check's own text reached the simulated user in 16\% of its sent replies; with that text removed, the check changed success by +3.3 (97.5\% interval [$-$1.5, 8.5]) when only a call could replace the reply and by +4.5 ([$-$0.8, 10.0]) when the reply could also be rewritten, neither detected, and failures shifted from early endings to wrong writes and transfers as before.

%% file: tables/benchmarks.tex
\begin{table}[t]
\centering
\footnotesize
\setlength{\tabcolsep}{3.5pt}
\begin{tabular}{@{}lccccl@{}}
\toprule
Benchmark & R1 & R2 & R3 & R4 & User \\
\midrule
BFCL V4 multi-turn & \checkmark & \checkmark & \checkmark & \checkmark & scripted \\
$\tau$-bench & \checkmark & \checkmark & writes & \checkmark & simulated \\
$\tau^2$ retail, airline & \checkmark & \checkmark & $\circ$ & $\circ$ & simulated \\
$\tau^2$ telecom & \checkmark & \checkmark & $\circ$ & \checkmark & acts on state \\
AppWorld & \checkmark & \checkmark & $\circ$ & \checkmark & none \\
ToolSandbox & \checkmark & \checkmark & $\circ$ & $\circ$ & simulated \\
ACEBench, agent & \checkmark & \checkmark & $\circ$ & \checkmark & simulated \\
\bottomrule
\end{tabular}
\caption{Stateful tool-use benchmarks used by related work against the requirements of \S\ref{sec:setup-env}: R1 persistent state, R2 a copyable environment, R3 gold actions for every step, R4 an official evaluation without a judge. \checkmark: met; $\circ$: in part; writes: gold for every write.}
\label{tab:benchmarks}
\end{table}

%% file: tables/where_value.tex
\begin{table*}[t]
\centering
\footnotesize
\setlength{\tabcolsep}{3pt}
\begin{tabular}{llcccccc}
\toprule
 & & Would-be & Rejected & After the & Correct & \multicolumn{2}{c}{Would-be first error} \\
\cmidrule(lr){7-8}
Agent & Benchmark & first error & call & first error & call & earlier labels & V3 rule \\
\midrule
Qwen3-4B & BFCL & \begin{tabular}[t]{@{}c@{}}+9.5\\ {\scriptsize [5.4, 14.3]}\end{tabular} & \begin{tabular}[t]{@{}c@{}}+6.2\\ {\scriptsize [2.7, 9.7]}\end{tabular} & \begin{tabular}[t]{@{}c@{}}+0.3\\ {\scriptsize [$-$0.5, 1.1]}\end{tabular} & \begin{tabular}[t]{@{}c@{}}$-$1.5\\ {\scriptsize [$-$3.7, 0.5]}\end{tabular} & \begin{tabular}[t]{@{}c@{}}+8.1\\ {\scriptsize [5.0, 11.2]}\end{tabular} & \begin{tabular}[t]{@{}c@{}}+6.9\\ {\scriptsize [4.6, 9.4]}\end{tabular} \\
Qwen3-8B & BFCL & \begin{tabular}[t]{@{}c@{}}+10.4\\ {\scriptsize [5.6, 15.6]}\end{tabular} & \begin{tabular}[t]{@{}c@{}}+6.7\\ {\scriptsize [3.2, 10.3]}\end{tabular} & \begin{tabular}[t]{@{}c@{}}+0.4\\ {\scriptsize [0.1, 0.9]}\end{tabular} & \begin{tabular}[t]{@{}c@{}}$-$0.9\\ {\scriptsize [$-$2.7, 1.0]}\end{tabular} & \begin{tabular}[t]{@{}c@{}}+8.6\\ {\scriptsize [5.3, 12.2]}\end{tabular} & \begin{tabular}[t]{@{}c@{}}+7.9\\ {\scriptsize [5.5, 10.6]}\end{tabular} \\
Qwen3-14B & BFCL & \begin{tabular}[t]{@{}c@{}}+13.5\\ {\scriptsize [9.2, 18.5]}\end{tabular} & \begin{tabular}[t]{@{}c@{}}+6.4\\ {\scriptsize [2.7, 10.1]}\end{tabular} & \begin{tabular}[t]{@{}c@{}}+0.4\\ {\scriptsize [$-$0.1, 0.9]}\end{tabular} & \begin{tabular}[t]{@{}c@{}}$-$1.9\\ {\scriptsize [$-$3.8, 0.1]}\end{tabular} & \begin{tabular}[t]{@{}c@{}}+9.5\\ {\scriptsize [6.1, 13.1]}\end{tabular} & \begin{tabular}[t]{@{}c@{}}+9.8\\ {\scriptsize [7.0, 12.7]}\end{tabular} \\
Qwen3-32B & BFCL & \begin{tabular}[t]{@{}c@{}}+12.4\\ {\scriptsize [6.0, 19.3]}\end{tabular} & \begin{tabular}[t]{@{}c@{}}+4.7\\ {\scriptsize [$-$2.9, 12.2]}\end{tabular} & \begin{tabular}[t]{@{}c@{}}$-$0.5\\ {\scriptsize [$-$2.7, 1.7]}\end{tabular} & \begin{tabular}[t]{@{}c@{}}+0.8\\ {\scriptsize [$-$2.5, 3.9]}\end{tabular} & \begin{tabular}[t]{@{}c@{}}+9.2\\ {\scriptsize [3.6, 15.0]}\end{tabular} & \begin{tabular}[t]{@{}c@{}}+12.4\\ {\scriptsize [7.8, 17.4]}\end{tabular} \\
Gemma-4-12B & BFCL & \begin{tabular}[t]{@{}c@{}}+10.9\\ {\scriptsize [3.7, 19.3]}\end{tabular} & \begin{tabular}[t]{@{}c@{}}+2.7\\ {\scriptsize [$-$3.3, 8.4]}\end{tabular} & \begin{tabular}[t]{@{}c@{}}$-$1.3\\ {\scriptsize [$-$3.6, 0.8]}\end{tabular} & \begin{tabular}[t]{@{}c@{}}$-$0.4\\ {\scriptsize [$-$2.4, 1.5]}\end{tabular} & \begin{tabular}[t]{@{}c@{}}+7.0\\ {\scriptsize [1.5, 12.2]}\end{tabular} & \begin{tabular}[t]{@{}c@{}}+9.0\\ {\scriptsize [4.4, 13.6]}\end{tabular} \\
\midrule
Qwen3-4B & $\tau$ retail & \begin{tabular}[t]{@{}c@{}}+2.9\\ {\scriptsize [$-$0.9, 6.2]}\end{tabular} & \begin{tabular}[t]{@{}c@{}}+3.4\\ {\scriptsize [$-$1.3, 8.6]}\end{tabular} & \begin{tabular}[t]{@{}c@{}}0.0\\ {\scriptsize [0.0, 0.0]}\end{tabular} & \begin{tabular}[t]{@{}c@{}}$-$0.5\\ {\scriptsize [$-$2.6, 1.4]}\end{tabular} & -- & -- \\
Qwen3-8B & $\tau$ retail & \begin{tabular}[t]{@{}c@{}}+5.2\\ {\scriptsize [1.7, 8.8]}\end{tabular} & \begin{tabular}[t]{@{}c@{}}$-$0.1\\ {\scriptsize [$-$4.4, 4.0]}\end{tabular} & \begin{tabular}[t]{@{}c@{}}$-$0.2\\ {\scriptsize [$-$0.8, 0.5]}\end{tabular} & \begin{tabular}[t]{@{}c@{}}+0.6\\ {\scriptsize [$-$0.5, 1.6]}\end{tabular} & -- & -- \\
Qwen3-14B & $\tau$ retail & \begin{tabular}[t]{@{}c@{}}+6.1\\ {\scriptsize [3.4, 9.1]}\end{tabular} & \begin{tabular}[t]{@{}c@{}}+4.0\\ {\scriptsize [$-$2.9, 11.2]}\end{tabular} & \begin{tabular}[t]{@{}c@{}}+1.0\\ {\scriptsize [0.0, 2.5]}\end{tabular} & \begin{tabular}[t]{@{}c@{}}$-$1.2\\ {\scriptsize [$-$2.9, 0.4]}\end{tabular} & -- & -- \\
Gemma-4-12B & $\tau$ retail & \begin{tabular}[t]{@{}c@{}}+1.9\\ {\scriptsize [$-$1.0, 5.3]}\end{tabular} & \begin{tabular}[t]{@{}c@{}}+3.0\\ {\scriptsize [$-$19.3, 23.7]}\end{tabular} & \begin{tabular}[t]{@{}c@{}}0.0\\ {\scriptsize [0.0, 0.0]}\end{tabular} & \begin{tabular}[t]{@{}c@{}}+1.4\\ {\scriptsize [$-$0.6, 3.3]}\end{tabular} & -- & -- \\
Qwen3-8B & $\tau$ airline & \begin{tabular}[t]{@{}c@{}}+10.8\\ {\scriptsize [2.7, 17.8]}\end{tabular} & \begin{tabular}[t]{@{}c@{}}$-$4.4\\ {\scriptsize [$-$13.8, 3.7]}\end{tabular} & \begin{tabular}[t]{@{}c@{}}+1.0\\ {\scriptsize [0.0, 3.8]}\end{tabular} & \begin{tabular}[t]{@{}c@{}}+0.3\\ {\scriptsize [$-$2.7, 3.7]}\end{tabular} & -- & -- \\
\bottomrule
\end{tabular}
\caption{A second look helps most at would-be first errors. Effect of one random plain second look on task success in points, with 95\% cluster-bootstrap intervals, by the label of the proposed call. The last two columns count rejected calls as errors, under the official evaluation and the V3 rule. $\tau$-bench: test tasks.}
\label{tab:value}
\end{table*}

%% file: tables/thoughts.tex
\begin{table*}[t]
\centering
\scriptsize
\setlength{\tabcolsep}{4.5pt}
\begin{tabular}{@{}lrcrcrcc@{}}
\toprule
 & \multicolumn{2}{c}{All, paired} & \multicolumn{2}{c}{Writes$^\ast$} & \multicolumn{2}{c}{Replies, questions$^\ast$} & \\
\cmidrule(lr){2-3}\cmidrule(lr){4-5}\cmidrule(lr){6-7}
Act-onomy code & Rates & Difference & Rates & Difference & Rates & Difference & $\kappa$ (AC1) \\
\midrule
Memory & 45/42 & +3.8 [$-$6.3, 13.8] & 46/49 & $-$2.8 [$-$15.5, 10.7] & 44/41 & +3.1 [$-$13.0, 18.9] & 0.35 (0.34) \\
Planning & 47/81 & \textbf{$-$33.5 [$-$41.9, $-$25.4]} & 68/86 & \textbf{$-$18.5 [$-$30.0, $-$7.3]} & 34/33 & +1.3 [$-$16.6, 18.2] & 0.63 (0.70) \\
\hspace{0.7em}Decompose task & 15/47 & \textbf{$-$31.2 [$-$40.5, $-$22.2]} & 27/40 & $-$12.9 [$-$28.9, 3.0] & 4/7 & $-$2.2 [$-$10.1, 6.1] & 0.63 (0.77) \\
\hspace{0.7em}Formulate a workflow or plan & 32/53 & \textbf{$-$21.9 [$-$31.0, $-$13.4]} & 41/48 & $-$6.6 [$-$19.2, 6.7] & 26/28 & $-$2.3 [$-$17.8, 12.5] & 0.57 (0.58) \\
Reasoning & 96/92 & +4.6 [0.0, 9.3] & 93/90 & +3.2 [$-$3.9, 11.2] & 98/98 & +0.3 [$-$4.1, 5.9] & 0.50 (0.88) \\
\hspace{0.7em}Comparing \& Ranking & 11/8 & +2.3 [$-$2.7, 7.6] & 13/4 & \textbf{+9.4 [2.4, 16.5]} & 7/11 & $-$3.5 [$-$12.1, 4.4] & 0.67 (0.93) \\
Evaluate & 70/62 & +8.1 [$-$0.4, 16.3] & 80/59 & \textbf{+20.6 [8.0, 32.7]} & 63/74 & $-$11.0 [$-$26.8, 4.7] & 0.48 (0.73) \\
\hspace{0.7em}Evaluating without ground truth & 31/22 & +9.2 [1.3, 16.7] & 39/15 & \textbf{+24.2 [12.1, 36.2]} & 27/26 & +1.1 [$-$12.1, 14.1] & 0.64 (0.74) \\
Deciding & 16/13 & +2.7 [$-$3.4, 8.6] & 29/14 & \textbf{+14.7 [2.6, 26.9]} & 7/2 & +4.6 [$-$0.9, 10.2] & 0.78 (0.87) \\
\hspace{0.7em}Decide under uncertainty & 11/10 & +0.8 [$-$4.7, 6.1] & 24/12 & +11.9 [0.8, 22.9] & -- & -- & 0.63 (0.93) \\
Grounding & 74/59 & \textbf{+14.6 [7.4, 22.0]} & 53/50 & +3.8 [$-$7.3, 15.4] & 88/96 & $-$8.0 [$-$15.9, 0.1] & 0.52 (0.63) \\
\hspace{0.7em}Interact with digital environments & 12/33 & \textbf{$-$20.8 [$-$27.2, $-$13.5]} & 22/40 & \textbf{$-$17.7 [$-$32.2, $-$4.1]} & -- & -- & 0.53 (0.58) \\
\hspace{0.7em}Interact with users & 62/30 & \textbf{+32.7 [24.0, 40.9]} & 33/15 & \textbf{+18.5 [7.4, 29.2]} & 86/96 & $-$9.8 [$-$17.8, $-$1.5] & 0.87 (0.89) \\
Executing & 10/12 & $-$1.9 [$-$8.1, 4.2] & 13/10 & +3.4 [$-$5.6, 12.0] & 8/2 & +5.9 [$-$0.4, 11.4] & 0.22 (0.86) \\
\hspace{0.7em}Terminating & 5/0 & \textbf{+4.6 [1.7, 7.7]} & -- & -- & 8/2 & +5.9 [$-$0.4, 11.4] & -- \\
Reflection & 37/35 & +2.7 [$-$6.8, 12.1] & 41/59 & \textbf{$-$18.5 [$-$32.7, $-$4.2]} & 38/15 & \textbf{+22.4 [8.0, 38.3]} & 0.73 (0.80) \\
\hspace{0.7em}Reflect on errors and failures & 32/25 & +6.9 [$-$1.6, 15.7] & 30/47 & $-$16.1 [$-$29.5, $-$3.1] & 35/15 & +20.0 [5.8, 35.3] & 0.97 (0.98) \\
\bottomrule
\end{tabular}
\caption{Before wrong writes, the thinking agent's reasoning less often included planning and reflection; exploratory. Share (\%) of Qwen3-8B's thoughts with each Act-onomy code \citep{gao2026actonomy}, as would-be first errors/correct, and the difference in points with a 95\% interval; $^\ast$compared post hoc within decision types. Bold: Benjamini--Hochberg $q<0.05$; --: below 5\% in both. Last column: agreement with an independent second pass.}
\label{tab:thoughts}
\end{table*}

%% file: tables/stop_main.tex
\begin{table}[t]
\centering
\footnotesize
\setlength{\tabcolsep}{3pt}
\begin{tabular}{@{}llrcr@{}}
\toprule
Check & Think & Succ. & $\Delta$ vs.\ plain look & Tokens \\
\midrule
No check & -- & 18.1 & $-$12.3 [$-$18.2, $-$6.9] & 464 \\
SRI & no & 23.9 & $-$6.6 [$-$11.0, $-$2.2] & 791 \\
SRI & yes & 29.7 & $-$0.8 [$-$2.9, 1.5] & 2{,}518 \\
Plain look & no & 28.5 & $-$1.9 [$-$6.9, 2.9] & 873 \\
Plain look & yes & 30.5 & -- & 2{,}612 \\
Stop check & yes & 31.0 & +0.5 [$-$1.6, 2.8] & 2{,}346 \\
Unrelated & yes & 19.1 & $-$11.4 [$-$16.9, $-$6.3] & 2{,}545 \\
\bottomrule
\end{tabular}
\caption{At the decision to stop, content added no detected gain to a plain second look at the reply, and unrelated content removed its gain. Qwen3-8B on the 320 held-out BFCL entries: task success (\%), difference from a plain look with thinking with 95\% intervals, and tokens per entry.}
\label{tab:stop}
\end{table}

%% file: tables/online_main.tex
\begin{table*}[t]
\centering
\footnotesize
\setlength{\tabcolsep}{3pt}
\begin{minipage}[t]{0.53\textwidth}
\centering
\begin{tabular}[t]{@{}>{\raggedright\arraybackslash}p{3.9cm}rrrr@{}}
\toprule
\multicolumn{5}{@{}l}{\textit{A. Qwen3-8B}} \\
Policy & Runs & Official & V3 & Tokens \\
\midrule
No second look & 2 & 18.1 & 14.2 & 464 \\
\midrule
\multicolumn{5}{@{}l}{\textit{Existing methods, adapted to proposed calls}} \\
TwinCheck & 6 & 18.8 & 14.4 & 467 \\
GATS, perfect simulator & 6 & 20.3 & 17.7 & 6{,}160 \\
Reinforced Agent & 6 & 19.3 & 16.5 & 3{,}292 \\
Reviewer (Qwen3-14B) & 6 & 20.2 & 17.3 & 3{,}063 \\
SABER mutating check & 6 & 19.9 & 16.1 & 3{,}400 \\
SABER reflection & 6 & 18.6 & 14.5 & 3{,}274 \\
Uncertainty gate & 6 & 17.7 & 14.5 & 1{,}153 \\
\multicolumn{5}{@{}l}{\textit{Existing method at the decision to stop}} \\
SRI & 6 & 23.9 & 17.4 & 791 \\
\midrule
\multicolumn{5}{@{}l}{\textit{Second looks at the two decisions}} \\
Stop check alone & 6 & 31.0 & 21.5 & 2{,}346 \\
Always-on second look & 6 & 21.4 & 18.1 & 3{,}294 \\
Always-on + stop check & 6 & 35.4 & 28.2 & 5{,}386 \\
Provenance + stop check & 6 & 35.7 & 27.0 & 2{,}949 \\
Always-on + evidence cue + stop check (our policy) & 6 & 39.3 & 32.3 & 5{,}134 \\
\quad provenance only & 4 & 38.1 & 30.9 & 5{,}253 \\
\quad dry run only & 4 & 36.7 & 30.2 & 5{,}220 \\
\midrule
\multicolumn{5}{@{}l}{\textit{Reference: the thinking agent}} \\
Thinking agent & 3 & 39.1 & 33.3 & 5{,}670 \\
Thinking agent + stop check & 3 & 45.4 & 35.8 & 7{,}926 \\
\quad + always-on second look & 3 & 42.7 & 32.8 & 12{,}202 \\
\quad + always-on with evidence cue & 3 & 43.3 & 34.5 & 11{,}982 \\
\bottomrule
\end{tabular}
\end{minipage}\hfill
\begin{minipage}[t]{0.46\textwidth}
\centering
\begin{tabular}[t]{@{}lrcc@{}}
\toprule
\multicolumn{4}{@{}l}{\textit{B. Evidence cue added to always-on + stop check}} \\
Agent & Runs & $\Delta$ Official & $\Delta$ V3 \\
\midrule
Qwen3-4B & 3 & +4.3 [0.6, 8.2] & +4.7 [1.4, 8.2] \\
Qwen3-8B & 6 & +4.0 [1.5, 6.5] & +4.1 [1.7, 6.7] \\
Qwen3-14B & 3 & +4.3 [0.9, 7.8] & +4.8 [2.3, 7.4] \\
Qwen3-32B & 3 & +5.2 [2.2, 8.3] & +3.4 [0.7, 6.2] \\
Gemma & 3 & +1.8 [$-$3.0, 6.2] & +0.5 [$-$3.5, 4.4] \\
\bottomrule
\end{tabular}
\end{minipage}
\caption{Online policies on the 320 held-out BFCL entries. (A) Qwen3-8B's task success (\%) under the official evaluation and the V3 rule, and tokens per entry; existing methods are our adaptations (Appendix~\ref{app:policies}). (B) Gain of the evidence cue over always-on second looks with the stop check, with 95\% intervals.}
\label{tab:online}
\end{table*}

%% file: tables/rules.tex
\begin{table}[t]
\centering
\footnotesize
\setlength{\tabcolsep}{3pt}
\begin{tabular}{@{}>{\raggedright\arraybackslash}p{1.3cm}>{\raggedright\arraybackslash}p{2.6cm}>{\raggedright\arraybackslash}p{3.3cm}@{}}
\toprule
Property & Supply & Evidence (points) \\
\midrule
Trigger & every call on BFCL without thinking; otherwise perfect timing & BFCL: perfect timing \textbf{+3.0}, gold action there \textbf{+38.9}; every call vs.\ perfect timing +0.4$^\ddagger$ (thinking \textbf{$-$4.9}, Gemma \textbf{+4.9}); probe vs.\ random +1.8\newline $\tau$: perfect timing \textbf{+2.0}, gold there \textbf{+32.0}; every call vs.\ perfect timing (synthetic) \textbf{$-$5.1} \\[2pt]
Decision to stop & a plain look at the reply; content and thinking added nothing detected & BFCL: look \textbf{+12.3} (14B \textbf{+12.0}), without thinking \textbf{+10.4}$^\dagger$; content +0.5 (14B +1.2); unrelated \textbf{$-$11.4}\newline $\tau$: stop check +0.3; with a 32B user \textbf{$-$5.8} \\[2pt]
Content at rejected calls & the dry run's error; not provenance or error types & BFCL: error \textbf{+8.1} (14B \textbf{+17.1}); provenance +0.6; true vs.\ wrong type +2.5\newline $\tau$: evidence cue $-$2.3 \\[2pt]
Content: ``incorrect'' & only with an exact trigger; not where a probe or provenance flags & BFCL: labels \textbf{+6.5}, probe gate +1.8, random $-$0.1; labels vs.\ gate \textbf{+4.7}; provenance +1.4\newline $\tau$: labels \textbf{+3.0} (plain \textbf{+2.0}); gold hint vs.\ true type \textbf{+4.1}, true vs.\ wrong $-$0.1 \\[2pt]
\bottomrule
\end{tabular}
\caption{Four rules for checks before execution and their evidence: changes in task success in points, for Qwen3-8B unless another agent is named. Bold: the interval excludes zero. $^\dagger$Not detected under the V3 rule; $^\ddagger$not met without the TwitterAPI scenarios.}
\label{tab:rules}
\end{table}

%% file: tables/overnight.tex
\begin{table*}[t]
\centering
\scriptsize
\setlength{\tabcolsep}{3pt}
\renewcommand{\arraystretch}{0.88}
\begin{tabular}{@{}l>{\raggedright\arraybackslash}p{6.4cm}>{\raggedright\arraybackslash}p{3.0cm}cc@{}}
\toprule
ID & Arm and contrast & Setting & Estimate [interval] (level) & Outcome \\
\midrule
\multicolumn{5}{@{}l}{\textit{A. Matched states, task success after continuing (Qwen3-8B unless named)}} \\
X1a & evidence cue without thinking $-$ plain look without thinking & rejected calls & +12.1 [2.8, 23.8] (97.5\%) & supported \\
X2 & second-look exchange kept in the history (evidence cue) & all states & +5.4 [$-$1.1, 13.2] (95\%) & not supported \\
X6 & mistake memory from development runs $-$ plain & would-be first errors & +9.3 [0.2, 21.0] (95\%) & supported \\
X6b & memory + evidence cue $-$ evidence cue & would-be first errors & +5.8 [$-$2.7, 17.4] (95\%) & not supported \\
X6c & memory without value examples $-$ plain & would-be first errors & +8.0 [$-$1.5, 21.7] (95\%) & not supported \\
X6d & memory without thinking $-$ plain without thinking & would-be first errors & +2.6 [$-$1.6, 8.9] (95\%) & not supported \\
X9 & past tool errors from other scenarios $-$ plain & would-be first errors & +0.2 [$-$6.3, 7.5] (95\%) & not supported \\
R-X6 & 8B memory, Qwen3-14B & would-be first errors & +1.0 [$-$6.2, 8.3] (95\%) & not supported \\
R-X6 & 8B memory, Gemma-4-12B & would-be first errors & +0.6 [$-$1.7, 3.0] (95\%) & not supported \\
R-X6own & own memory, Qwen3-14B & would-be first errors & $-$1.0 [$-$6.5, 4.0] (95\%) & not supported \\
R-X6own & own memory, Gemma-4-12B & would-be first errors & +4.0 [0.0, 11.6] (95\%) & not supported \\
X10 & mistake memory on $\tau$ (training split) $-$ plain & $\tau$ retail test states & +0.2 [$-$0.5, 1.0] (95\%) & not supported \\
\midrule
\multicolumn{5}{@{}l}{\textit{B. Online, confirmatory or replication (320 held-out BFCL entries)}} \\
X4 & stop check at every turn-ending reply, at most 2 per turn & Qwen3-8B, 6 vs 6 runs & +3.2 [0.4, 6.4] (95\%) & supported \\
R-X4 & same & Qwen3-14B, 3 vs 3 & +1.0 [$-$2.1, 4.2] (95\%) & not supported \\
R-X4 & same & Gemma-4-12B, 3 vs 3 & +1.6 [$-$0.7, 4.1] (95\%) & not supported \\
R-X4b & same & Qwen3-4B, 3 vs 3 & +1.7 [$-$1.5, 4.7] (95\%) & not supported \\
X7 & non-thinking look when the dry run errs, thinking otherwise: tokens & Qwen3-8B, 6 vs 6 & $-$731 [$-$1{,}105, $-$419] (95\%) & supported \\
X7 & same: success (two-sided) & Qwen3-8B, 6 vs 6 & $-$1.6 [$-$4.0, 0.7] (95\%) & two-sided \\
X8 & second-look exchange kept in the history$^{b}$ & Qwen3-8B, 6 vs 6 & $-$0.7 [$-$4.2, 3.0] (95\%) & not supported \\
\midrule
\multicolumn{5}{@{}l}{\textit{C. Information ablation and error visibility at matched states (Qwen3-8B unless named)}} \\
E1a & dry-run error only $-$ plain & rejected calls & +8.1 [2.0, 18.1] (97.5\%) & supported \\
E1b & provenance only $-$ plain & rejected calls & +0.6 [$-$0.6, 2.7] (97.5\%) & not supported \\
R-E1a & dry-run error only $-$ plain, Qwen3-14B & rejected calls & +17.1 [5.3, 30.3] (97.5\%) & supported \\
R-E1b & provenance only $-$ plain, Qwen3-14B & rejected calls & +6.4 [$-$1.0, 17.4] (97.5\%) & not supported \\
E2 & ``This call is incorrect.'' + provenance $-$ provenance & flagged would-be first errors & +1.4 [$-$1.2, 3.4] (95\%) & not supported \\
R-E2 & same, Qwen3-14B (descriptive) & flagged would-be first errors & $-$4.2 [$-$11.1, 0.0] (95\%) & descriptive \\
E3a & no second look: error shown $-$ suppressed after execution & rejected calls & +1.3 [$-$2.9, 6.6] (97.5\%) & not supported \\
E3b & plain second look's gain: suppressed $-$ shown & rejected calls & $-$0.6 [$-$3.0, 1.4] (97.5\%) & not supported \\
R-E3a & E3a, Qwen3-14B & rejected calls & +11.2 [2.9, 21.6] (97.5\%) & supported \\
R-E3b & E3b, Qwen3-14B & rejected calls & +0.2 [$-$6.4, 8.7] (97.5\%) & not supported \\
\midrule
\multicolumn{5}{@{}l}{\textit{D. Planned confirmation on new runs (320 held-out BFCL entries, seeds not used before)}} \\
CR-1a & second look at every call $-$ perfect timing (non-inferiority, margin 3) & Qwen3-8B, 3 vs 3 runs & +0.4 [$-$2.8, 3.7] (97.5\%) & supported$^\ddagger$ \\
CR-1b & probe trigger $-$ random trigger at its rate (gain below 3) & Qwen3-8B, 3 vs 3 & +1.8 [$-$0.4, 3.9] (97.5\%) & not supported \\
CR-4 & correctness feedback at exactly the wrong calls $-$ behind the triage gate & Qwen3-8B, 3 vs 3 & +4.7 [1.6, 8.2] (95\%) & supported \\
CR-2a & plain look at the reply $-$ no second look & Qwen3-14B, 3 vs 3 & +12.0 [6.6, 18.1] (97.5\%) & supported \\
CR-2b & plain look at the reply $-$ stop check (non-inferiority, margin 3) & Qwen3-14B, 3 vs 3 & $-$1.2 [$-$4.5, 2.0] (97.5\%) & not supported \\
\midrule
\multicolumn{5}{@{}l}{\textit{E. Who reconsiders: Qwen3-32B reconsiders Qwen3-8B's proposed calls, Qwen3-8B continues}} \\
K32-1 & gold hint to Qwen3-8B $-$ Qwen3-32B reconsidering without it & 311 matched states & +10.7 [2.5, 21.8] (97.5\%) & supported \\
K32-2 & Qwen3-32B reconsidering: gold hint $-$ plain second look & 311 matched states & +14.1 [5.1, 25.8] (97.5\%) & supported \\
\midrule
\multicolumn{5}{@{}l}{\textit{F. Tool error design: what the tool returns at rejected calls (matched states)}} \\
TE1 & BFCL message $-$ bare failure notice, unchecked rejected call & Qwen3-8B, 157 states & +0.6 [$-$1.9, 3.6] (97.5\%) & not supported \\
TE1 & same & Qwen3-14B, 152 states & +9.2 [1.2, 19.0] (97.5\%) & supported$^\ddagger$ \\
TE2 & dry-run look with the message $-$ with the bare notice & Qwen3-8B & +3.2 [$-$1.4, 9.0] (97.5\%) & not supported \\
TE2 & same & Qwen3-14B & +17.5 [1.7, 36.0] (97.5\%) & supported$^\ddagger$ \\
TE3 & dry-run look, valid values appended $-$ message alone & both agents, 133 states & +1.3 [$-$4.7, 7.9] (95\%) & not supported \\
\midrule
\multicolumn{5}{@{}l}{\textit{G. When to look for the thinking agent (320 held-out BFCL entries, new seeds)}} \\
TT & every call $-$ perfect timing (margin 3) & thinking agent & $-$4.9 [$-$7.7, $-$2.2] (95\%) & opposite detected \\
\midrule
\multicolumn{5}{@{}l}{\textit{H. When to look for another agent and on $\tau$-bench (new seeds)}} \\
TW-G & every call $-$ perfect timing (margin 3) & Gemma-4-12B, 320 held-out entries & +4.9 [0.9, 9.2] (97.5\%) & supported \\
TW-T & every call $-$ perfect timing (margin 3) & Qwen3-8B, 500 synthetic $\tau$ tasks & $-$5.1 [$-$8.2, $-$2.1] (97.5\%) & opposite detected \\
\midrule
\multicolumn{5}{@{}l}{\textit{I. Tools that verify the policy, at wrong writes that run without an error but that the validator rejects ($\tau$ retail test, matched states)}} \\
TV1 & second look showing the validator's error $-$ plain second look & Qwen3-8B, 134 states & $-$2.2 [$-$6.0, 1.2] (97.5\%) & not supported \\
TV2 & validating tools $-$ original tools, no second look & Qwen3-8B, 134 states & +5.2 [0.9, 11.4] (97.5\%) & supported \\
\midrule
\multicolumn{5}{@{}l}{\textit{J. The online policy on the 480 development entries (new seeds, isolated environment)}} \\
DR & policy $-$ no second look & Qwen3-8B, 3 vs 3 runs & +24.9 [19.8, 30.3] (95\%) & supported \\
\midrule
\multicolumn{5}{@{}l}{\textit{K. The online policy rerun in an isolated environment (320 held-out entries, new seeds)}} \\
ISO & policy $-$ no second look & Qwen3-8B, 3 vs 3 runs & +19.8 [13.4, 26.0] (95\%) & supported \\
\midrule
\multicolumn{5}{@{}l}{\textit{L. A conversation checker's report before the second look (BFCL matched states)}} \\
RG1 & Qwen3-8B checker $-$ plain second look & Qwen3-8B, 154 would-be first errors & +10.8 [$-$2.5, 27.8] (97.5\%) & not supported \\
RG2 & Qwen3-32B checker $-$ plain second look & Qwen3-8B, 154 would-be first errors & +13.2 [$-$1.2, 30.8] (97.5\%) & not supported \\
\midrule
\multicolumn{5}{@{}l}{\textit{M. Behavior-derived looks (320 held-out BFCL entries, new seeds, isolated environment)}} \\
PV & look at unsourced writes $-$ at other calls on the gold path (interaction) & 3 agents, 39 randomized runs & +2.9 [$-$0.2, 6.4] (95\%) & not supported \\
BT-W & look only at writes $-$ at every call & thinking agent & +1.6 [$-$1.2, 4.4] (95\%) & not supported \\
BT-U & look only at unsourced writes $-$ at every call (margin 3) & Qwen3-8B & $-$3.3 [$-$6.8, 0.2] (95\%) & not supported \\
\bottomrule
\end{tabular}
\caption{Additional planned experiments, each pre-specified and reported regardless of outcome: task success in points under the official evaluation unless the arm is tokens per entry. D, G, H: non-inferiority holds if the interval excludes a loss of 3 points, or for CR-1b a gain of 3. $^{b}$Run although its pilot was borderline. $^\ddagger$Not supported without the TwitterAPI scenarios (Table~\ref{tab:leak}).}
\label{tab:overnight}
\end{table*}

%% file: tables/sensitivity_twitter.tex
\begin{table*}[t]
\centering
\footnotesize
\setlength{\tabcolsep}{2pt}
\begin{tabular}{@{}lcc@{}}
\toprule
Result (BFCL, official evaluation) & All & Without TwitterAPI \\
\midrule
\multicolumn{3}{@{}l}{\textit{Online, held-out entries (320 / 264)}} \\
Policy $-$ no check (headline) & +21.2 [15.1, 27.1] & +22.3 [15.4, 29.1] \\
Stop check: always-on + stop $-$ always-on & +14.0 [9.4, 18.8] & +15.0 [9.9, 20.5] \\
Evidence cue: policy $-$ always-on + stop & +4.0 [1.5, 6.6] & +3.3 [0.6, 6.1] \\
SRI $-$ no check & +5.8 [1.9, 10.0] & +6.3 [1.8, 11.4] \\
CR-1a every call $-$ perfect timing (margin $-$3) & +0.4 [$-$2.8, 3.6] & +0.5 [$-$3.2, 3.9]$^\ddagger$ \\
CR-1b probe gate $-$ random & +1.8 [$-$0.4, 3.9] & +1.9 [$-$0.6, 4.4] \\
CR-4 correctness feedback: labels $-$ triage gate & +4.7 [1.7, 8.1] & +3.8 [0.5, 7.3] \\
CR-2a Qwen3-14B: look at reply $-$ none & +12.0 [6.4, 18.2] & +11.1 [4.8, 17.7] \\
CR-2b Qwen3-14B: look $-$ stop check & $-$1.2 [$-$4.4, 2.0] & $-$2.0 [$-$5.9, 1.6] \\
TT thinking: every call $-$ perfect timing & $-$4.9 [$-$7.7, $-$2.2] & $-$5.2 [$-$8.3, $-$2.3] \\
\multicolumn{3}{@{}l}{\textit{Matched states (Qwen3-8B 311 / 254; TE 157 / 129 and 152 / 124)}} \\
K32-1 gold hint to 8B $-$ 32B without & +10.7 [2.5, 21.8] & +9.8 [0.1, 23.0] \\
K32-2 32B: gold hint $-$ plain & +14.1 [5.1, 25.8] & +13.6 [2.9, 27.4] \\
TE1 message $-$ bare notice, Qwen3-8B & +0.6 [$-$1.9, 3.6] & +0.8 [0.0, 3.5] \\
TE1 same, Qwen3-14B & +9.2 [1.2, 19.0] & +9.7 [0.0, 21.5]$^\ddagger$ \\
TE2 dry-run look, message $-$ notice, Qwen3-8B & +3.2 [$-$1.4, 9.0] & +2.1 [$-$1.9, 7.4] \\
TE2 same, Qwen3-14B & +17.5 [1.7, 36.0] & +18.3 [$-$0.2, 39.6]$^\ddagger$ \\
TE3 valid values appended, both agents & +1.3 [$-$4.7, 7.9] & +0.6 [$-$5.9, 8.7] \\
\bottomrule
\end{tabular}
\caption{Key results with and without the 14 held-out scenarios whose TwitterAPI could pass mentions between entries in a process; post hoc. Intervals are at each test's level; the first column is resampled with the second, so it can differ from the main text in the last digit. $^\ddagger$The conclusion changes without these scenarios.}
\label{tab:leak}
\end{table*}